%% file: main.tex
\documentclass[10pt,twocolumn,letterpaper]{article}

\usepackage[pagenumbers]{cvpr}

\input{preamble}
\usepackage{wrapfig}
\usepackage{graphicx}
\usepackage{booktabs}
\usepackage{multirow}
\usepackage{tabularray}
\usepackage[innercaption]{sidecap}
\usepackage{colortbl}
\usepackage[accsupp]{axessibility}
\usepackage{float}
\usepackage{makecell}
\usepackage{caption}
\usepackage{stfloats}
\IfFileExists{soul.sty}{\usepackage{soul}}{}
\usepackage{xcolor}
\usepackage{xspace}
\usepackage{arydshln}
\IfFileExists{soul.sty}{\sethlcolor{cyan!15}}{}

\newcommand{\ours}{\cellcolor{MidnightBlue!8}}

\newcommand{\tablestyle}[1]{%
  \small
  \setlength{\aboverulesep}{2pt}%
  \setlength{\belowrulesep}{2pt}%
  \renewcommand{\arraystretch}{1}%
  \setlength{\tabcolsep}{#1}%
  \vspace{-2mm}%
}

\newcommand{\method}{SketchSmith\xspace}
\newcommand{\seg}{\texttt{[SEG]}\xspace}
\newcommand{\Ma}{M_a}
\newcommand{\Mv}{M_v}
\newcommand{\pMa}{\hat{M}_a}
\newcommand{\pMv}{\hat{M}_v}
\newcommand{\Eoc}{E$_\text{OC}$\xspace}
\newcommand{\Eso}{E$_\text{SO}$\xspace}
\newcommand{\slot}[1]{$\langle$#1$\rangle$}
\newcommand{\groupline}{\noalign{\vskip 0.6pt}\hdashline\noalign{\vskip 0.9pt}}

\definecolor{cvprblue}{rgb}{0.21,0.49,0.74}
\usepackage[pagebackref,breaklinks,colorlinks,allcolors=cvprblue]{hyperref}

\def\confName{CVPR}
\def\confYear{2027}

\title{\vspace{-18.923pt}SketchSmith: Seeing What Should Be There, Not Just What Is Drawn\vspace{-6mm}}

\author{
\textbf{\href{https://chaitron.github.io}{Chaitat Utintu}}$^{1,2}$, \hspace{.3cm}
\textbf{\href{https://thecoder1012.github.io}{Arkaprabha Basu}}$^{1,3}$, \hspace{.3cm}
\textbf{\href{https://www.surrey.ac.uk/people/anjan-dutta}{Anjan Dutta}}$^{4}$, \hspace{.3cm}
\textbf{\href{https://www.surrey.ac.uk/people/yi-zhe-song}{Yi-Zhe Song}}$^{1}$\\[-2pt]
{\normalsize $^{1}$ SketchX, Surrey Institute for People-Centred Artificial Intelligence (PAI), University of Surrey}\\[-2pt]
{\normalsize $^{2}$ UKRI AI: CDT in AI for Digital Media Inclusion \hspace{.4cm} $^{3}$ CoSTAR National Lab \hspace{.4cm} $^{4}$ CVSSP, University of Surrey}\\[-2pt]
{\normalsize\texttt{\{chaitat.u, a.basu, anjan.dutta, y.song\}@surrey.ac.uk}}
}

\begin{document}

\twocolumn[{%
\renewcommand\twocolumn[1][]{#1}%
\maketitle
    \captionsetup{type=figure}
    \vspace{-0.6cm}
    \centering
    \includegraphics[width=\textwidth]{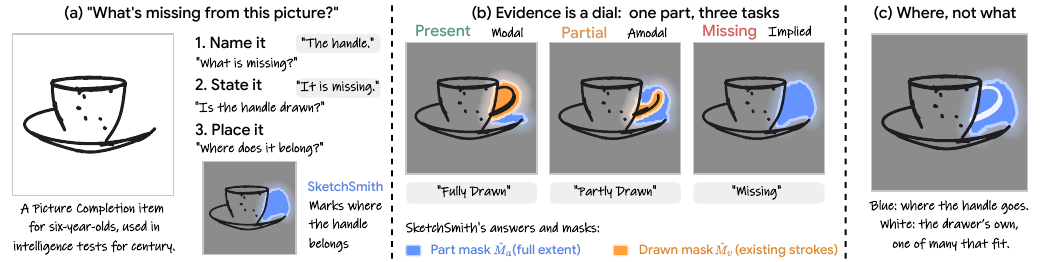} \\[-0.2cm]
    \caption{\textbf{What is missing from this picture?} (a) A drawing with a part left out has been an intelligence-test item for a century~\cite{binet1908,yerkes1921,wechsler1939}, because the answer is not on the page. We pose it to LVLMs at three levels: name, state and place. Our task names the part and asks for the other two. (b) Deleting strokes sets the evidence for a part to all, some or none, giving modal, amodal and implied-part segmentation with exact ground truth. \method answers each with a statement, the full extent $\hat{M}_a$ (blue) and the drawn strokes $\hat{M}_v$ (orange). (c) The rest of the object fixes \emph{where} a missing part belongs, but not \emph{what} it looks like.}
    \label{fig:teaser}
    \vspace{3mm}
}]

\begin{abstract}
A drawing with a part left out, such as a cup without its handle, has been an intelligence-test item for a century, because the answer is not on the page and finding it takes knowing what a cup looks like. We ask the same of large vision-language models (LVLMs). Asked what a cup is missing, a model can guess ``the handle'' without looking, so we make it point. It must state whether a named part is fully drawn, partly drawn or missing, and segment it even when no stroke of it exists, a task we call \textit{implied-part segmentation}. Sketches make the question clean. A line drawing is pure structure, a missing stroke leaves no trace, and deleting labelled strokes yields all three cases with exact ground truth. On unseen categories and human sketches, ten off-the-shelf models see only what is drawn. None says that a part is missing, and all score below a baseline that ignores the instruction. The knowledge is there nonetheless. Fine-tuning LISA-13B lifts its missing-part IoU from 6.6 to 42.9, and what remains wrong is place, not shape. \method, our LVLM, segments before it states, decodes extent and drawn strokes from one token, places the part with a Locus Map, leads both benchmarks and resolves goals that name no part. Finding the hole is the hard part, and a frozen pretrained inpainting model then fills it.
\end{abstract}

\section{Introduction}
\label{sec:intro}
Show a six-year-old a drawing of a cup without its handle and ask what is missing, and they answer at once. Pictures with a part left out have been an intelligence-test item for a century~\cite{binet1908,yerkes1921,wechsler1939}, placed at age six by Terman~\cite{terman1916}, because the answer is not on the page. Nothing in the drawing marks the absence, so the child must know what a cup looks like and compare the drawing against it. We ask the same of large vision-language models (LVLMs). Can they tell what should be there from what is drawn?

For a model, naming the missing part is not the test. Asked what a drawing of a cup is missing, a language model will guess ``the handle'' because cups usually have one, whether or not it has looked at the drawing, and frontier VLMs name a missing part far more often than they place it (\cref{tab:probe}). The test is to point, and then to draw the part in. We therefore pose Picture Completion as segmentation, since a mask cannot be produced from the word alone, and complete the drawing once the hole is found. Today's LVLMs segment only what they can see. Referring expression segmentation~\cite{refcoco} returns the region a phrase names, and reasoning segmentation~\cite{lisa} decodes a mask for an indirect query. In both, the part is fully visible. Amodal reasoning segmentation~\cite{aura} extends the mask behind an occluder, where a visible piece of the part anchors the rest. The Picture Completion item that children pass~\cite{terman1916,wechsler1939} is the case that neither covers, in which the part was never drawn. We call it \textit{implied-part segmentation} and pose the three cases as one task. Given a sketch and a part, a model states whether the part is fully drawn, partly drawn or missing, and segments both its drawn strokes and its full extent (\cref{fig:teaser}). Asked for the handle of that cup, it must decide on which side the handle goes and how large it is. Neither is in the image, yet the rest of the cup fixes both.

Sketches make the question well posed, for three reasons. A line drawing is what a person keeps of an object once texture, colour and context are discarded, so nothing is left to match but structure. A missing stroke leaves no trace, since empty canvas looks the same everywhere, whereas in a photograph an absent part shows as damage, an artefact or the hole handed to an inpainting model, each of which marks where to look. Strokes are also discrete and labelled, so the evidence for one part can be set to all, some or none~\cite{controlsketchpart}. One object and one query then yield modal, amodal and implied-part segmentation (\cref{fig:teaser}b), with exact ground truth at a scale no annotation could reach.

Our benchmark is built from ControlSketch-Part~\cite{controlsketchpart}, whose strokes are labelled by part, by deleting the strokes of a part. The deleted strokes are only one of many ways to draw that part, so we do not ask the model to reproduce them. The ground truth is the region they occupied, which rewards the right place and size rather than a particular shape. We test on object categories never seen in training, and on human QuickDraw sketches~\cite{spg}.

Three findings follow. First, current models see only what is drawn. Eight off-the-shelf reasoning and part segmenters with up to 14B parameters stop at the drawn strokes of a partly drawn part, never say that a part is missing, and reach at most 10.2 IoU on missing parts, below a baseline that ignores the instruction and returns the largest empty region of the sketch. The blindness to absence reported for photographs~\cite{missingbench,pope} is thus spatial too, as the models cannot point. Second, the knowledge of what should be there can be elicited. Fine-tuning LISA-13B raises its missing-part IoU from 6.6 to 42.9 on categories it never saw, and the model carries over to QuickDraw sketches without further training. Third, what the models lack is a spatial sense of absence. Missing-part errors are errors of placement rather than shape, and telling the model the coarse position of the part raises its missing-part IoU from 37.9 to 44.2.

How does the six-year-old do it? They look at the whole cup before saying anything, they keep what is drawn apart from what a cup should have, and they know where a handle goes. \method is an LVLM built to do the same, in three parts. First, \textit{Segment-then-State Decoding} emits the segmentation token before the presence statement, so that the masks are computed from the sketch rather than from a label the model may get wrong. With the statement first, partly drawn parts lose up to 3.1 IoU. Second, an \textit{Extent-Ink Twin Decoder} reads the same token with two mask decoders, one for the full extent of the part and one for its drawn strokes, and an \textit{Absence-Rate Conditioner} tells the extent decoder how much of the part is absent, so that what should be there and what is there are never confused. Third, since placement is the bottleneck, a \textit{Locus Map} scores every image patch for the part from what the model knows about the object and hands the map to both decoders as a prompt, so that they start from a location rather than a blank canvas. A sparse sketch also invites a shortcut that the child never takes, reading any blank space as the named part, and \textit{Counterpart Queries}, which ask about fully drawn parts of incomplete sketches during training, counter it. \method achieves the best mean IoU on both benchmarks.

Finding the hole is the hard part, and filling it then follows. The two masks say where a part should go and where it already is, which is what an editor needs, so a pretrained inpainting model that is never trained on our data completes, removes and replaces parts under instruction. The LVLM reasons and the inpainting model renders.

Our contributions are as follows:
\begin{itemize}
\itemsep0em
\item Implied-part segmentation, which asks an LVLM how much of a named part is drawn and where it belongs, with a benchmark of present, partly drawn and missing parts on unseen categories and human sketches.
\item Evidence from fourteen models and a Counterpart Probe that LVLMs segment only what is drawn, that stroke-level supervision elicits the knowledge of what should be there, and that what they lack is a spatial sense of absence.
\item \method, a presence-aware LVLM with Segment-then-State Decoding, an Extent-Ink Twin Decoder, an Absence-Rate Conditioner and a Locus Map, which achieves the best mean IoU on both benchmarks and resolves goals that name no part.
\item Reasoning sketch completion and editing from the two masks, with a frozen inpainting model.
\end{itemize}

\begin{figure*}[t]
    \centering
    \includegraphics[width=\textwidth]{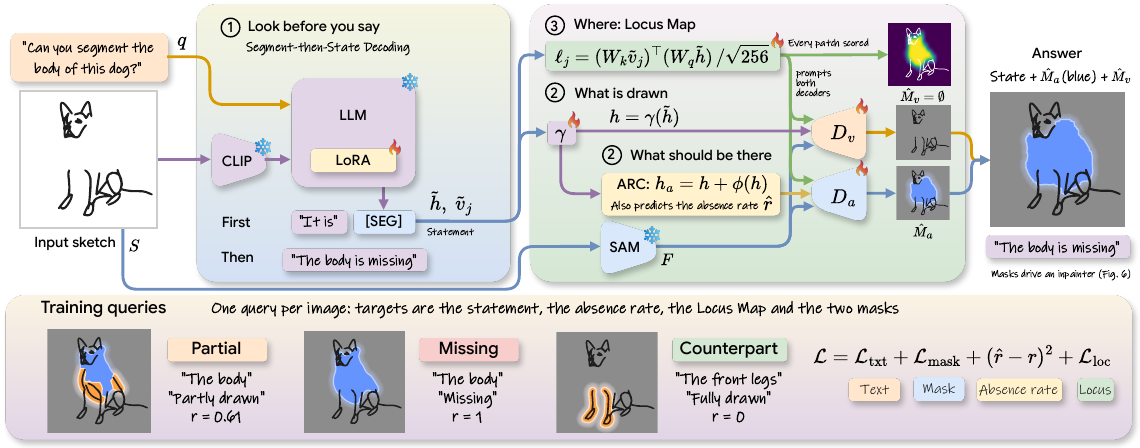}
    \vspace{-20pt}
    \caption{\textbf{Overview of \method.} \textit{Top:} The LVLM reads the sketch $S$ and the instruction $q$ and answers with \seg before the presence statement (\textcircled{\scriptsize 1} Segment-then-State Decoding). The \seg state $\tilde{h}$ feeds three heads. The ink decoder $D_v$ segments what is drawn through $h = \gamma(\tilde{h})$, and the extent decoder $D_a$ segments what should be there through the Absence-Rate Conditioner (ARC), which shifts $h$ to $h_a$ and predicts the absence rate $\hat{r}$ (\textcircled{\scriptsize 2}). The Locus Map scores each patch for the part and prompts both decoders with the map $\ell$ (\textcircled{\scriptsize 3}). Both decoders read frozen SAM features $F$. Flames mark trained modules and snowflakes frozen ones. \textit{Bottom:} The three training query types with their targets ($\Ma$ in blue, $\Mv$ in orange) and losses. A counterpart query asks about a fully drawn part of an incomplete sketch.}
    \vspace{-15pt}
    \label{fig:method}
\end{figure*}

\section{Related Work}
\label{sec:related}

\myparagraph{LVLMs for Visual Grounding} LISA~\cite{lisa} extends referring segmentation~\cite{refcoco} to reasoning segmentation, decoding a mask with SAM~\cite{sam} from a language model embedding. Later, LVLMs ground answers as points~\cite{molmo}, boxes~\cite{qwenvl} or masks~\cite{paligemma,glamm}, yet assume the referent is visible. GRES~\cite{gres} and GSVA~\cite{gsva} reject expressions with no target and return no mask, whereas we predict where the target should be. Parts remain hard to ground even when visible~\cite{ophrg,partonomy}, LVLMs hallucinate absent objects~\cite{pope}, and ten leading VLMs fail to notice removed parts in photographs~\cite{missingbench}. We find similar limitations on sketches, where missing-part localisation can be evaluated precisely. Likewise, open-vocabulary part segmenters~\cite{vlpart,partclipseg,partcatseg} require no language model but can only segment drawn parts.

\myparagraph{Amodal Segmentation and Placement} Amodal segmentation predicts the occluded extent of an object~\cite{amodalinstance,semanticamodal,pix2gestalt}, and AURA~\cite{aura} makes it queryable in language with a visible and an amodal mask decoder, an occlusion condition encoder \Eoc that regresses the occlusion rate, and a spatial occlusion encoder \Eso. In all of these, a visible fragment anchors the mask and fixes its scale and pose. A partly drawn part is the sketch counterpart of this setting, whereas a missing part offers no fragment at all. Object placement networks~\cite{graconet,topnet} predict where to insert an object into a photograph, but they are handed the object, whereas our model receives only a part name and must infer where the part goes and how far it extends.

\myparagraph{Sketch Completion and Editing} Stroke-level part labels exist for synthetic~\cite{controlsketchpart} and human~\cite{spg} sketches, and sketch abstraction~\cite{sketchabstraction} and on-the-fly retrieval~\cite{sketchlessformore} study sketches from which strokes are absent. Sketch completion models continue what the drawer started, from Sketch-RNN~\cite{sketchrnn}, SketchHealer~\cite{sketchhealer} and DoodlerGAN~\cite{doodlergan} to diffusion over strokes~\cite{sketchknitter} or pixels~\cite{sketchrevive}, but none states which part is absent or where it belongs, and none takes an instruction. Sketch synthesis by stroke optimisation~\cite{clipasso,clipascene} or by an LVLM agent~\cite{sketchagent}, and part-based sketch editing~\cite{controlsketchpart,autosketch}, need the strokes they modify. Inpainting models~\cite{ldm,blended,flux} fill a hole they are handed, and instruction-based editors~\cite{sdedit,instructp2p,qwenimageedit,nanobanana} need no region but cannot control where an edit appears. We treat finding that region, from the instruction and the object alone, as a task.

\section{Proposed Method}
\label{sec:proposed}
\myparagraph{Overview}
SketchSmith extends reasoning segmentation in three ways (\cref{fig:method}). It determines how much of the queried part is drawn, segments both its full extent and existing strokes, and locates parts that leave no visual evidence. \textit{Segment-then-State Decoding} emits the segmentation token before the presence statement, as in ``It is \seg. The legs are missing.'', so that neither decoder conditions on a label the model may get wrong. An \textit{Extent-Ink Twin Decoder} predicts the part mask $\hat{M}_a$ and the drawn mask $\hat{M}_v$ from a shared \seg query, while an \textit{Absence-Rate Conditioner} (ARC) adjusts the part-mask decoder's query according to how much of the part is absent. A \textit{Locus Map} scores each image patch for the queried part and uses the resulting spatial map to prompt both decoders. During training, \textit{Counterpart Queries} ask about another, fully drawn part of an incomplete sketch, preventing the model from interpreting any missing region as the absence of the queried part.

\subsection{Task Formulation}
\label{sec:task}
Let $S$ be a raster sketch and $q$ an instruction naming one of its parts $p$ or a goal that implies it. Given $S$ and $q$, $f$ predicts
\begin{equation}
  f(S, q) = (y,\; \hat{M}_a,\; \hat{M}_v),
\end{equation}
where $y \in \{\textit{present}, \textit{partial}, \textit{missing}\}$ indicates how much of $p$ is drawn, corresponding to modal, amodal and implied-part segmentation, respectively. The state $y$ is expressed in text, while the part mask $\hat{M}_a$ covers the full extent of $p$ and the drawn mask $\hat{M}_v$ covers the region assigned to its existing strokes. For the target masks, $\Mv = \Ma$ when the part is present and $\Mv = \emptyset$ when it is missing. An editor can fill $\hat{M}_a$ to complete a part, erase $\hat{M}_v$ to remove it, or combine both operations to replace it. For vector sketches, the strokes under $\hat{M}_v$ can simply be deleted. Since a part that was never drawn has no single true outline, $\Ma$ represents a relaxed region rather than a stroke-tight fill (\cref{sec:experiments}). We train with named parts only and define the \textit{absence rate} as $r = 1 - |\Mv| / |\Ma|$, which is 0 for a present part, 1 for a missing part and between 0 and 1 for a partial one. ARC predicts this from the \seg query.

\subsection{Presence-Aware Part Grounding}
\label{sec:grounding}
\myparagraph{Segment-then-State Decoding}
We keep LISA's question and answer templates (\eg ``Can you segment the legs of this dog?'', ``It is \seg.'') and append a presence statement in a fixed form, namely ``The legs are fully drawn'', ``partly drawn'' or ``missing''. Since decoding is causal, the \seg state, and hence both masks, is computed before the model commits to a presence label, while the subsequent statement can attend to both the sketch and \seg. Placing the statement before \seg allows incorrect presence predictions to influence mask generation. In particular, predicting the statement first reduces IoU on partly drawn parts, whose presence state is the hardest to predict, by 1.1 points (\cref{tab:ablation}), with reductions of up to 3.1 points on validation and with full descriptions. At test time, the presence label is extracted from the statement, and the drawn mask $\hat{M}_v$ is set to empty when the label is \textit{missing}, ensuring that a part predicted as missing is not assigned any drawn strokes.

\myparagraph{Extent-Ink Twin Decoder}
As in LISA~\cite{lisa}, the last-layer state $\tilde{h}$ of \seg is projected by an MLP into a query $h = \gamma(\tilde{h})$ for SAM~\cite{sam} mask decoders, which use features $F = E(S)$ from a frozen SAM image encoder $E$. The part mask (the extent) and the drawn mask (the ink) serve different purposes: the former captures the full extent of the part, while the latter follows its strokes. We therefore decode both masks using separate decoders from a shared query,
\begin{equation}
  \hat{M}_a = D_a(F, h_a), \qquad \hat{M}_v = D_v(F, h),
  \label{eq:dual}
\end{equation}
where $h_a$ is the conditioned query defined below. The ink decoder $D_v$ is initialised as a copy of the extent decoder $D_a$, so both agree at the start of training, while $D_v$ learns to follow the drawn strokes. Its Dice term is applied only to non-empty targets, because Dice gives almost no gradient for the empty drawn mask of a missing part, whereas binary cross-entropy drives that prediction to zero.

\myparagraph{Absence-Rate Conditioner}
A two-layer MLP $\phi$ shifts the query $h_a = h + \phi(h)$, while a linear head predicts the absence rate, $\hat{r} = \sigma(w^{\top}\phi(h))$. The shifted query provides a graded presence signal to the decoder responsible for predicting the full extent of the part, including missing regions. ARC is motivated by AURA's \Eoc~\cite{aura}, but our rate measures how much of a part is absent from the drawing rather than hidden by another object.

\subsection{Locating Implied Parts}
\label{sec:locus}
Accurately locating a missing part is a major challenge in implied-part segmentation. In a diagnostic model, missing-part IoU showed little dependence on part size but correlated strongly (0.85) with the IoU of the predicted box. When the model predicted the coarse position of the part as one of nine image cells, an incorrect prediction, usually in a neighbouring cell, shifted the mask and reduced missing-part IoU by 2.5 points. Conversely, providing the correct cell increased IoU from 37.9 to 44.2. These observations motivate predicting location densely within the network.

\myparagraph{Locus Map}
Let $\tilde{h}$ be the \seg state and $\tilde{v}_1, \dots, \tilde{v}_N$ the last-layer states of the $N = 256$ image tokens, corresponding to a $16 \times 16$ CLIP~\cite{clip} patch grid. Two linear maps $W_q, W_k \in \mathbb{R}^{256 \times d}$, where $d$ is the hidden size, compute a score for each patch,
\begin{equation}
  \ell_j = \frac{(W_k \tilde{v}_j)^{\top} (W_q \tilde{h})}{\sqrt{256}}, \qquad j = 1, \dots, N.
  \label{eq:locus}
\end{equation}
The resulting $16 \times 16$ score map is supervised using binary cross-entropy against the fraction of each patch covered by $\Ma$, giving the localisation loss $\mathcal{L}_{\mathrm{loc}}$. Since the \seg state encodes information from both the instruction and the whole sketch, the map provides query-conditioned spatial guidance for locating the target part. The map is then resized to the low-resolution feature space of SAM and passed to both decoders as a dense mask prompt. Consequently, the mask losses also supervise it, enabling both decoders to predict masks from spatially guided representations.

\begin{figure*}[t]
    \centering
    \includegraphics[width=\textwidth]{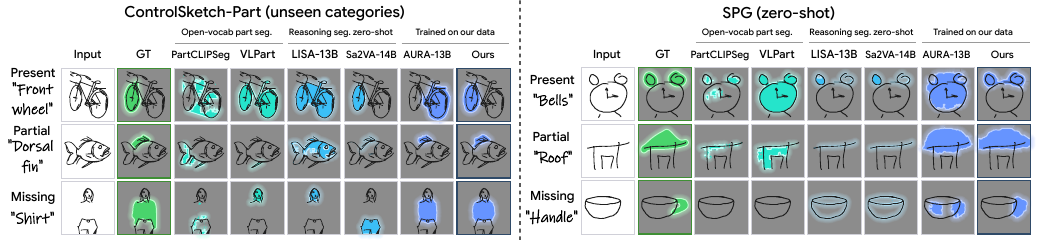}
    \vspace{-20pt}
    \caption{\textbf{Qualitative comparison.} Each row queries a fully drawn, partly drawn or missing part, named on the left. Ground-truth masks are in green, and predictions in teal for open-vocabulary part segmenters, light blue for zero-shot LVLMs and blue for models trained on our data. Zero-shot models follow the drawn strokes, whereas \method also covers the erased and the missing extent of the part.}
    \vspace{-10pt}
    \label{fig:qualitative}
\end{figure*}

\subsection{Training}
\label{sec:training}
\myparagraph{Objective}
With unit weights, the training loss is
\begin{equation}
\begin{aligned}
  \mathcal{L} = {} & \mathcal{L}_{\mathrm{txt}} + \mathcal{L}_{\mathrm{BCE}}(\hat{M}_a, \Ma) + \mathcal{L}_{\mathrm{Dice}}(\hat{M}_a, \Ma) \\
  & + \mathcal{L}_{\mathrm{BCE}}(\hat{M}_v, \Mv) + [\Mv \neq \emptyset]\,\mathcal{L}_{\mathrm{Dice}}(\hat{M}_v, \Mv) \\
  & + (\hat{r} - r)^2 + \mathcal{L}_{\mathrm{loc}}.
\end{aligned}
\label{eq:objective}
\end{equation}

\myparagraph{Counterpart Queries}
Each training image carries one query, which is present, partial or missing with probabilities 0.10, 0.30 and 0.38, respectively, or a counterpart query with probability 0.22. A counterpart query uses a partial or missing sketch but asks about a different, fully drawn part, whose answer is ``fully drawn'' and whose masks correspond to that part's region (\cref{fig:method}, bottom). This mix, chosen on the validation split, makes the three presence statements approximately equally frequent. Without counterpart queries, the model may interpret any gap as the absence of the queried part, a shortcut particularly common in line drawings. In the 7B design, counterpart queries reduce the proportion of fully drawn parts incorrectly classified as missing in the Counterpart Probe from 40.5 to 23.5\%, while improving their IoU by 5.2 points. However, removing them improves missing-part IoU on the benchmark by $2.1 \pm 0.7$ points, since the missing region always corresponds to the queried part. With three queries per image, as in LISA, the additional queries all target drawn parts, and only 9.5\% of partial parts in the test categories are correctly recognised. Half of the questions use the short part name and the other half its full description.

\section{Experiments}
\label{sec:experiments}
\myparagraph{Dataset} ControlSketch-Part~\cite{controlsketchpart} provides vector sketches of 100 categories with every stroke assigned to a described part. We keep parts consisting of at least two strokes and covering at least 2\% of the object's hull and render each (sketch, part) pair three times at $1024 \times 1024$ pixels: complete (present), with 30--70\% of the part's strokes removed in a spatially coherent manner (partial), and with all its strokes removed (missing). The part mask extends the part's strokes by a smooth margin that also closes narrow gaps, such as the body between two wings, while the drawn mask keeps the pixels nearer to a remaining stroke than to a removed one. We swap the released split, training on 85 categories with 5\% of their sketches held out for validation, and testing on 15 unseen ones (169,533, 8,435 and 34,985 queries, respectively). Questions use short part names such as \textit{legs}. On SPG~\cite{spg}, 20,000 QuickDraw~\cite{sketchrnn} sketches of 25 categories with stroke-level part labels, the same pipeline gives 2,814 test sketches and 5,852 parts evaluated in all three states. Ten SPG categories also occur in training, and \method scores alike on them and on the other fifteen (45.0 and 43.6 mean IoU). \textit{Sketches in progress:} SPG also records the drawing order. Cutting 200 of its test sketches, eight per category, after every stroke and querying every part gives 3,116 queries, 2,136 of them on a part the drawer has not finished rather than one we removed (\cref{fig:progress}), each labelled by how many of its strokes are drawn.%
\begin{table*}[t]
    \centering
    \caption{\textbf{Implied-part segmentation.} Part-mask IoU (\%) with short part names. ControlSketch-Part test categories are unseen in training, and no method is trained or tuned on SPG. $^\dagger$Trained on our data with the same schedule as SketchSmith, keeping each method's own recipe. The Largest-Gap Baseline predicts the largest ink-free region inside the sketch's convex hull and ignores the instruction.}
    \label{tab:main}
    \tablestyle{5pt}
    \begin{tabular}{l<{\hspace{12pt}}l cccc cccc}
        \toprule
        & & \multicolumn{4}{c}{\textbf{ControlSketch-Part}~\cite{controlsketchpart} (unseen)} & \multicolumn{4}{c}{\textbf{SPG}~\cite{spg} (zero-shot)} \\
        \cmidrule(lr){3-6} \cmidrule(lr){7-10}
        & & \textbf{Present} & \textbf{Partial} & \textbf{Missing} & & \textbf{Present} & \textbf{Partial} & \textbf{Missing} & \\
        \textbf{Method} & \textbf{Backbone} & \small(modal) & \small(amodal) & \small(implied) & \textbf{Mean} & \small(modal) & \small(amodal) & \small(implied) & \textbf{Mean} \\
        \midrule
        Largest-Gap Baseline & -- & -- & -- & 18.0 & -- & -- & -- & 12.9 & -- \\
        \hdashline
        \multicolumn{10}{l}{\textbf{\emph{Open-vocabulary part segmentation, zero-shot}}} \\
        VLPart~\cite{vlpart} & Swin-B & 25.1 & 16.2 & 8.3 & 16.6 & 24.7 & 15.3 & 7.4 & 15.8 \\
        PartCLIPSeg~\cite{partclipseg} & CLIP ViT-B/16 & 27.3 & 22.0 & 10.2 & 19.8 & 26.1 & 17.8 & 6.9 & 16.9 \\
        PartCATSeg~\cite{partcatseg} & CLIP ViT-B/16 & 19.7 & 14.5 & 8.2 & 14.1 & 23.7 & 18.7 & 8.5 & 17.0 \\
        \hdashline
        \multicolumn{10}{l}{\textbf{\emph{Reasoning segmentation, zero-shot}}} \\
        LISA-13B~\cite{lisa} & LLaVA-13B & 27.9 & 15.3 & 6.6 & 16.6 & 25.5 & 13.1 & 5.2 & 14.6 \\
        GSVA-13B~\cite{gsva} & LLaVA-13B & 23.3 & 13.9 & 7.0 & 14.7 & 23.0 & 12.9 & 6.6 & 14.2 \\
        GLaMM~\cite{glamm} & LLaVA-1.5-7B & 29.1 & 16.4 & 6.7 & 17.4 & 29.8 & 15.7 & 6.4 & 17.3 \\
        Sa2VA-8B~\cite{sa2va} & InternVL3-8B & 29.0 & 17.7 & 6.3 & 17.7 & 30.9 & 19.4 & 7.6 & 19.3 \\
        Sa2VA-14B~\cite{sa2va} & InternVL3-14B & 29.0 & 18.0 & 7.3 & 18.1 & 35.7 & 21.0 & 7.4 & 21.4 \\
        \hdashline
        \multicolumn{10}{l}{\textbf{\emph{Trained on our dataset}}} \\
        LISA-13B$^\dagger$~\cite{lisa} & LLaVA-13B & 56.3 & 49.4 & 42.9 & 49.5 & 43.2 & 39.7 & 34.8 & 39.2 \\
        GSVA-13B$^\dagger$~\cite{gsva} & LLaVA-13B & 55.6 & 48.4 & 41.3 & 48.4 & 41.5 & 39.0 & \textbf{35.2} & 38.6 \\
        AURA-13B$^\dagger$~\cite{aura} & LLaVA-13B & 58.2 & 51.2 & 41.7 & 50.4 & 41.8 & 38.8 & 34.4 & 38.3 \\
        \ours\textbf{SketchSmith (ours)} & \ours LLaVA-13B & \ours\textbf{61.6} & \ours\textbf{52.6} & \ours\textbf{44.1} & \ours\textbf{52.8} & \ours\textbf{54.4} & \ours\textbf{43.6} & \ours 34.2 & \ours\textbf{44.1} \\
        \bottomrule
        \vspace{-28pt}
    \end{tabular}
\end{table*}

\myparagraph{Implementation Details} For a fair comparison with LISA, GSVA and AURA, \method uses their LLaVA~\cite{llava} LVLM with SAM ViT-H~\cite{sam} mask decoders and starts from the released LISA-13B weights~\cite{lisa}. We fine-tune LoRA~\cite{lora} adapters (rank 8) on the query and value projections together with both mask decoders, the \seg projection, ARC, the Locus Map, the token embeddings and the output layer, with the image encoders frozen. Training runs for 25,000 steps with a batch size of 8 and a learning rate of $3 \times 10^{-4}$ (11 hours on one H200 GPU). We keep the checkpoint with the best validation IoU and decode greedily.

\myparagraph{Evaluation Metrics} We report part-mask IoU for present, partial and missing parts and their mean, presence accuracy from the generated statement, and drawn-mask IoU on partial parts. The \textit{Counterpart Probe} asks for a different, fully drawn part on each missing-part input. All methods share 200 pairs per state, so differences are paired, and presence is compared with an exact McNemar test.

\myparagraph{Competitors} All competitors (\cref{tab:main}) receive the same short part names. The \textit{open-vocabulary part segmenters} VLPart~\cite{vlpart}, PartCLIPSeg~\cite{partclipseg} and PartCATSeg~\cite{partcatseg} use the category's part names as vocabulary, and we keep the queried part's region within the convex hull of the sketch. Zero-shot settings are tuned on our validation split. The \textit{reasoning segmentation} LVLMs LISA~\cite{lisa}, GSVA~\cite{gsva}, GLaMM~\cite{glamm} and Sa2VA~\cite{sa2va} run zero-shot (7B variants in the supplementary). \textit{Trained on our dataset}, LISA-13B$^\dagger$ and GSVA-13B$^\dagger$ start from their released weights with their own recipes, and AURA-13B$^\dagger$, which has no public code, is implemented as described from our initialisation. No $\dagger$ model uses Counterpart Queries or a presence statement, which only \method produces.

\subsection{Qualitative Evaluation}
In \cref{fig:qualitative}, open-vocabulary part segmenters and zero-shot LVLMs tend to follow the drawn strokes. Even on present parts, they often spill onto neighbouring regions, covering both wheels of the bicycle or the face of the alarm clock. On partly drawn parts, they stop at the ink and never reach the erased top of the roof. On missing parts, they return an empty or near-empty mask, as for the handle of the cup, or incorrectly segment another drawn part, such as the face or trousers of the woman whose shirt is missing. Trained on our data, AURA-13B$^\dagger$ learns to extend its mask into empty canvas but often misplaces it. It segments the rear wheel rather than the front one and scatters the handle over the cup. SketchSmith places every queried part, covering both bells, the roof and the empty canvas beside the cup where the handle belongs (61 to 90 IoU on these six queries).

\subsection{Quantitative Evaluation}
\myparagraph{Named Parts}
Every model segments present parts best and missing parts worst (\cref{tab:main}), suggesting that the absence of evidence, rather than the part itself, makes the task difficult. Off-the-shelf models barely segment implied parts. No zero-shot method exceeds 10.2 IoU on missing parts on either benchmark, and all fall below the Largest-Gap Baseline, which ignores the instruction. GSVA never uses its rejection token on our inputs, and Sa2VA-14B, the strongest zero-shot LVLM, scores below 5\% IoU on 61.5\% of the missing parts. Increasing model size does not help either: from 7B to 13B, LISA and GSVA gain at most 2.3 IoU on missing parts (supplementary), and Sa2VA gains 1.0 on ControlSketch-Part from 8B to 14B. The ability can nevertheless be learnt. Fine-tuning on our data lifts LISA-13B from 6.6 to 42.9 IoU on missing parts, and the trained models carry over to SPG. SketchSmith achieves the best mean IoU on both benchmarks, 52.8 and 44.1, respectively, $2.4 \pm 0.6$ and $4.8 \pm 0.6$ points above the strongest trained competitor on each, and the best IoU in every state of ControlSketch-Part. The strongest trained competitor is AURA-13B$^\dagger$ on ControlSketch-Part and LISA-13B$^\dagger$ on SPG. Both gains exceed three paired standard errors, and, unlike its competitors, SketchSmith states presence, correctly for 67.0\% of the queries and 70.0\% of the missing parts (chance 33.3\%). Its gain is largest on present parts, 3.4 to 6 points on ControlSketch-Part and 11.2 to 12.9 on SPG, and smallest on missing parts, 1.2 to 2.8 points on ControlSketch-Part and within a point on SPG, where the Locus Map finds the part less often (69 against 85\%).

\myparagraph{Picture Completion at Three Levels} The intelligence-test item names no part, so we pose it at three levels on 100 missing-part sketches of \cref{tab:main} (\cref{tab:probe}). A model must \emph{name} the missing part in response to ``What is missing from this drawing?'', scored against the part name and synonyms, \emph{state} whether a named part is drawn, and \emph{place} it with a box, with a mask counting as its box. The best frontier VLM, Gemini 4 Argon, names the part in 61\% of drawings, against 73\% for people, states that it is missing in 51\% (chance 33\%) and places it at 34.8 IoU, barely above the 31.8 of a box around the sketch. It places the part with an IoU of at least 50 in 24\% of them, half the share of people, which is Picture Completion in miniature. The models know what a cup has, but cannot mark out where its handle goes. Given the part, \method places it
best, at 55.2 IoU, and states that it is missing in 72\% of sketches.

\begin{table}[!t]
    \centering
    \caption{\textbf{Picture Completion at three levels} on 100 missing-part sketches of unseen categories. Name and State (\%) are right answers on the part's name and presence, Place is the box IoU with the part, and Placed (\%) the share at IoU $\geq 50$.}
    \label{tab:probe}
    \tablestyle{5pt}
    \begin{tabular}{l<{\hspace{6pt}}cccc}
        \toprule
        \textbf{Model} & \textbf{Name}\,$\uparrow$ & \textbf{State}\,$\uparrow$ & \textbf{Place}\,$\uparrow$ & \textbf{Placed}\,$\uparrow$ \\
        \midrule
        Sketch-Box Baseline & -- & -- & 31.8 & 14.0 \\
        Humans & 73.0 & 63.0 & 49.3 & 48.0 \\
        \hdashline
        GPT-5.5~\cite{gpt55} & 17.0 & 17.0 & 20.8 & 3.0 \\
        Claude Opus 5.5~\cite{claudeopus55} & 41.0 & 38.0 & 29.1 & 11.0 \\
        Gemini 4 Argon~\cite{gemini4argon} & \textbf{61.0} & 51.0 & 34.8 & 24.0 \\
        Sa2VA-14B~\cite{sa2va} & 20.0 & 12.0 & 24.1 & 7.0 \\
        LISA-13B$^\dagger$~\cite{lisa} & -- & -- & 53.3 & 64.0 \\
        \ours\textbf{\method (ours)} & \ours -- & \ours\textbf{72.0} & \ours\textbf{55.2} & \ours\textbf{65.0} \\
        \bottomrule
    \end{tabular}
    \vspace{-20pt}
\end{table}

\myparagraph{Instruction Sensitivity}
Asking for a different, fully drawn part on the missing-part input should move the mask to that part. \method does so. Its masks for the original and counterpart queries overlap by only 19.6 IoU, and the latter covers the newly named part with 60.6 IoU, close to the 61.6 it reaches on present parts. It identifies that part as fully drawn in 73.0\% of these queries and as missing in 13.0\%, indicating a remaining tendency towards the gap shortcut that Counterpart Queries counter. Trained competitors, without Counterpart Queries, cover the named part with only 49.7 to 53.2 IoU, 5.0 to 6.2 points below their own present-part IoU. Zero-shot LVLMs also move their masks, but seldom onto the named part, showing that mask movement alone does not establish instruction following.

\begin{figure}[!h]
    \centering
    \includegraphics[width=\linewidth]{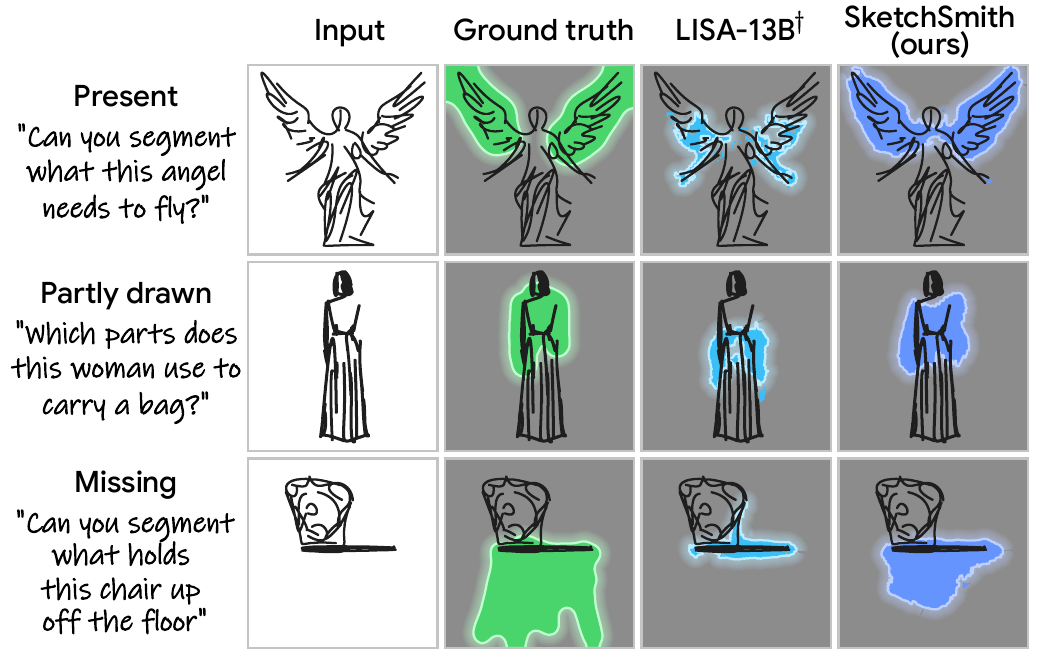}
    \vspace{-22pt}
    \caption{\textbf{Goal instructions.} One goal per state. Ground truth is in green, LISA-13B$^\dagger$ in light blue and \method in blue.}
    \label{fig:goal}
    \vspace{-2mm}
\end{figure}

\myparagraph{Goal Instructions}
A goal instruction does not explicitly name a part. ``Can you segment what this angel needs to fly?'' must be resolved to the wings, which part segmenters cannot identify from their vocabulary of part names alone. In \method the language model turns the entire instruction into the \seg query, so a goal reaches the decoders although none was seen in training. On two goals for each of 22 test parts with an everyday function, in all three states, the goal mask of \method matches its named-part mask (IoU $\geq 50$) in 57\% of the queries against 39\% for LISA-13B$^\dagger$, and reaches 40.5 IoU against 32.1 ($8.4 \pm 2.7$), most on present and partly drawn parts (\cref{fig:goal}).

\begin{figure}[!t]
    \centering
    \includegraphics[width=\linewidth]{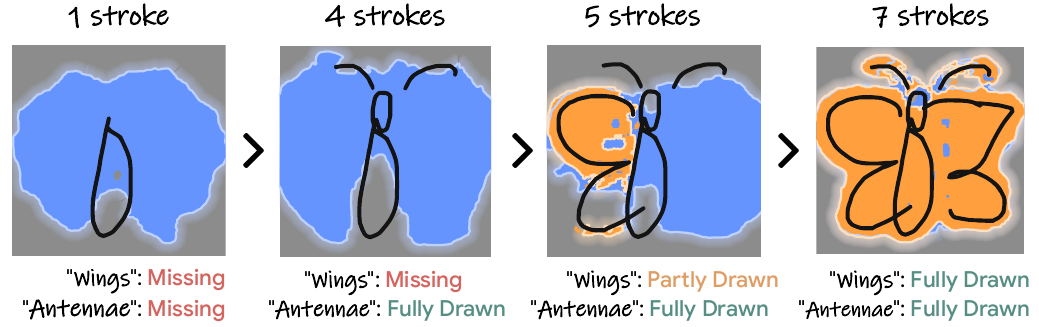}
    \vspace{-20pt}
    \caption{\textbf{A sketch in progress.} A QuickDraw butterfly after 1, 4, 5 and all 7 of its strokes, in drawing order, queried for ``the wings''. \method's part mask $\hat{M}_a$ (blue) and drawn mask $\hat{M}_v$ (orange) at each step, with the true state of the wings and the antennae underneath. The wings are placed around the body before any of their strokes is drawn, and the drawn mask follows the first wing.}
    \label{fig:progress}
    \vspace{-15pt}
\end{figure}

\myparagraph{Sketches in Progress}
A benchmark built by deleting parts invites the objection that real sketches do not lose parts at random. An unfinished drawing lacks parts according to the order in which they are drawn. On the 3,116 queries of the truncated SPG sketches, \method reaches 58.4 and 45.8 IoU on present and partly drawn parts, respectively, without having seen a truncated sketch during training, against 41.3 and 37.5 for LISA-13B$^\dagger$ (gaps of more than ten standard errors, clustered by sketch), and 43.4 against 35.2 averaged over the three states. Asked about a part that the drawer has not reached yet, it says that the part is missing in 84.5\% of the queries. In \cref{fig:progress}, it places the wings of a butterfly on both sides of its body before any wing stroke is drawn.

\subsection{Downstream Tasks}
\label{sec:downstream}
The masks guide FLUX.1 Fill~\cite{flux}, a rectified-flow inpainting model~\cite{sd3} that we do not train. Completion fills $\hat{M}_a$ with the named part, removal erases $\hat{M}_v$, which requires no renderer on a white background, and replacement combines both operations. On vector sketches, the strokes under $\hat{M}_v$ can be deleted exactly, and we report this variant alongside the raster one. We compare with the LVLM sketching agent SketchAgent~\cite{sketchagent} and the instruction-based editors Qwen-Image-Edit~\cite{qwenimageedit} and Nano Banana~\cite{nanobanana}, which are given the instruction alone. We report FID and stroke IoU for completion, following SketchRevive~\cite{sketchrevive}, the part ink left after removal, and the change outside the part (\cref{tab:downstream}).

\begin{table}[H]
    \centering
    \caption{\textbf{Reasoning sketch editing} on ControlSketch-Part test categories. Completion reports FID and stroke IoU (\%), removal the part's ink left (Resid., \%), and Out.\ the share of ink outside the part that changes (\%). Masked rows erase $\hat{M}_v$ or delete its strokes, and ground-truth (GT) masks bound what a better mask could add.}
    \label{tab:downstream}
    \tablestyle{2.4pt}\footnotesize
    \begin{tabular}{l ccc cc}
        \toprule
        & \multicolumn{3}{c}{\textbf{Completion}} & \multicolumn{2}{c}{\textbf{Removal}} \\
        \cmidrule(lr){2-4} \cmidrule(lr){5-6}
        \textbf{Method} & \textbf{FID}\,$\downarrow$ & \textbf{IoU}\,$\uparrow$ & \textbf{Out.}\,$\downarrow$ & \textbf{Resid.}\,$\downarrow$ & \textbf{Out.}\,$\downarrow$ \\
        \midrule
        GT masks + FLUX.1 Fill & 44.8 & 26.7 & 0.9 & 0.0 & 18.4 \\
        \hdashline
        SketchAgent~\cite{sketchagent} & 89.5 & 11.3 & 27.5 & -- & -- \\
        Qwen-Image-Edit~\cite{qwenimageedit} & 126.2 & 16.4 & 46.5 & 27.1 & 23.8 \\
        Nano Banana~\cite{nanobanana} & 72.9 & \textbf{19.4} & 25.9 & 28.5 & \textbf{16.8} \\
        \ours\textbf{SketchSmith + FLUX.1 Fill} & \ours\textbf{56.0} & \ours 14.9 & \ours\textbf{19.7} & \ours\textbf{10.9} & \ours 28.0 \\
        \ours\textbf{SketchSmith, stroke deletion} & \ours -- & \ours -- & \ours -- & \ours 11.0 & \ours 23.6 \\
        \bottomrule
    \end{tabular}
\end{table}

\begin{figure}[!t]
    \centering
    \includegraphics[width=\linewidth]{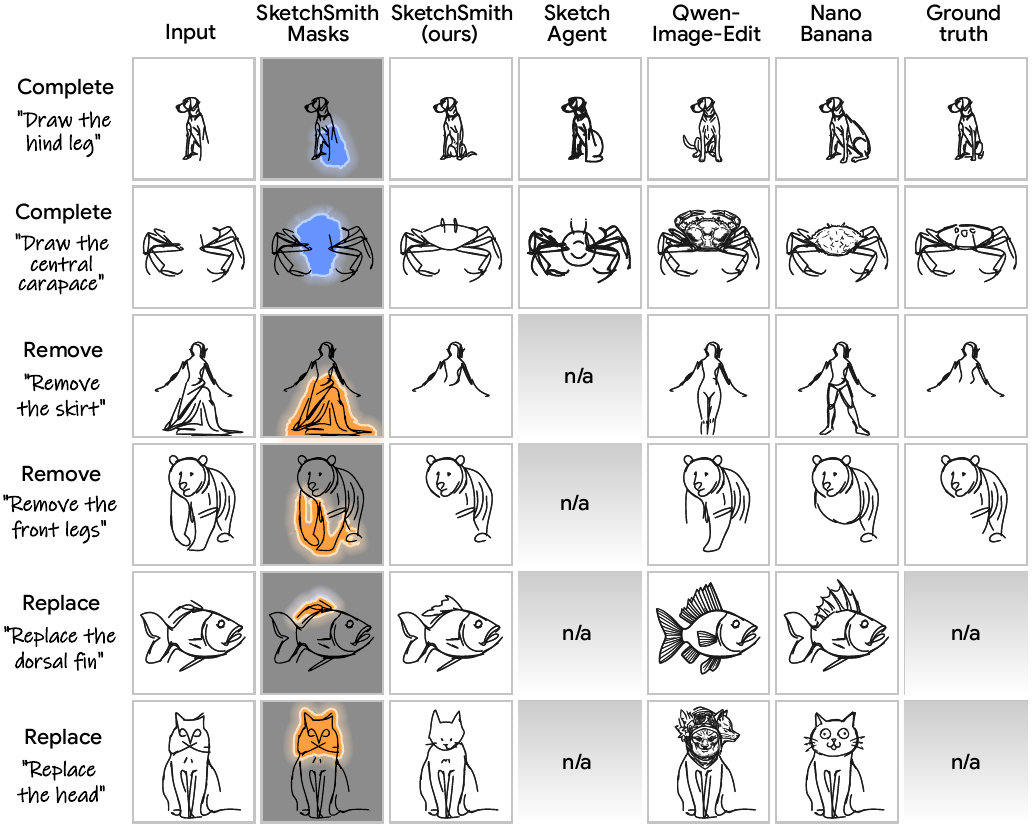}
    \vspace{-20pt}
    \caption{\textbf{Reasoning sketch editing.} \method fills the part mask $\hat{M}_a$ (blue) with FLUX.1 Fill, deletes the strokes under the drawn mask $\hat{M}_v$ (orange), and does both to replace a part. SketchAgent only adds strokes, and the two editors see no mask.}
    \label{fig:editing}
    \vspace{-15pt}
\end{figure}

\myparagraph{Reasoning Sketch Editing}
Editors given the instruction alone often change the sketch outside the queried part (\cref{fig:editing}). In completion, Qwen-Image-Edit changes more than half of the ink outside the part in 43.5\% of sketches, and Nano Banana in 17.5\%, against 5.5\% for \method. Both also deviate further from the complete sketches, with FID of 126.2 and 72.9, respectively, against 56.0. Qwen-Image-Edit often shades the line drawing, while SketchAgent draws the part in its own style (FID 89.5). With ground-truth masks, the same renderer reaches 26.7 IoU, suggesting that more accurate masks could reduce the remaining gap. In removal, deleting the strokes under $\hat{M}_v$ removes the whole part in 73.5\% of sketches, against 13.5\% and 12.0\% for the two editors. It also reduces changes to ink outside the part by 4.4 points compared with erasing $\hat{M}_v$, since each stroke is kept or deleted in its entirety.

\begin{figure}[!t]
    \centering
    \includegraphics[width=\linewidth]{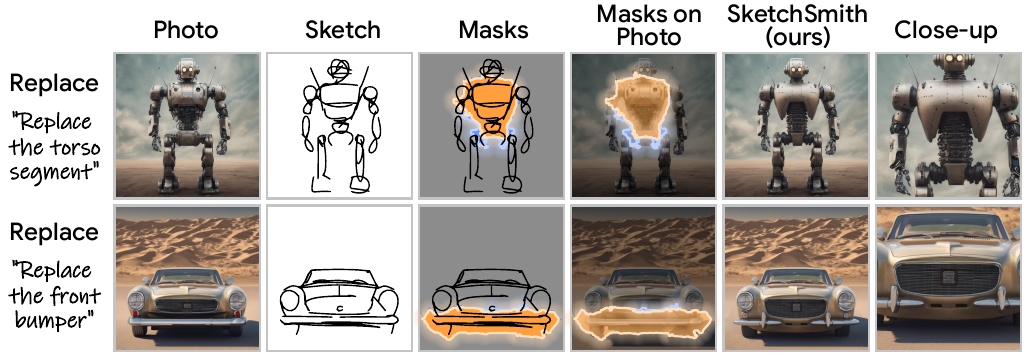}
    \vspace{-20pt}
    \caption{\textbf{Reasoning photo editing.} Masks predicted on the sketch drive FLUX.1 Fill on the image it was drawn from. The last column enlarges the edit.}
    \label{fig:photo}
    \vspace{-10pt}
\end{figure}

\myparagraph{Reasoning Photo Editing}
Each sketch in ControlSketch-Part was drawn from a photorealistic image~\cite{swiftsketch} and aligned with it, so masks predicted on the sketch cover the part in the image, which \method never sees. FLUX.1 Fill replaces the part within $\hat{M}_a \cup \hat{M}_v$, grown by 16 pixels, from the image caption and part name, and keeps pixels outside this region (\cref{fig:photo}). A segmenter fine-tuned only on sketches edits an image through the sketch drawn from it.

\subsection{Ablation on Design}
\label{sec:ablation}
\myparagraph{Occlusion Encoders}
Adding \Eso, ARC or both to the base leaves the masks unchanged (\cref{tab:ablation}), within 1.3 IoU against a paired standard error of about 0.8, but changes what the model says. ARC improves presence accuracy on missing parts from 56.0 to 64.0\% (McNemar $p = 0.011$), whereas \Eso lowers it on partial parts from 26.5 to 18.0\% ($p = 0.002$). Unlike an occluded part, a missing part has no visible fragment for a spatial map to extend, but its absence rate remains informative, so \method keeps ARC only.

\myparagraph{Locus Map}
Adding the Locus Map improves IoU across all three states by 2.3, 0.6 and 1.8 points, respectively ($\pm 0.7$ on missing parts), with similar improvements on validation and with full descriptions. In the final model, its peak falls within the missing part in 85.0\% of test queries, achieving 48.5 IoU compared with 19.6 when the peak falls outside.

\myparagraph{Model Size}
Scaling \method to a 13B LVLM and training for 25,000 steps improves IoU over the 7B model by 3.1, 4.2 and 4.4 points on present, partial and missing parts, respectively, while increasing presence accuracy from 64.0 to 67.0\% (last row of \cref{tab:ablation}).
\begin{table}[!h]
    \centering
    \caption{\textbf{Ablation} on ControlSketch-Part test categories (\%), every variant trained for 15,000 steps. Base combines the Extent-Ink Twin Decoder, Segment-then-State Decoding and Counterpart Queries on LISA-7B. Acc.\ is presence accuracy and $\Mv$ IoU the ink decoder's drawn-mask IoU on partial parts. Statement first moves the presence statement before \seg. The last row is \method of \cref{tab:main}, trained for 25,000 steps.}
    \label{tab:ablation}
    \tablestyle{3.2pt}
    \begin{tabular}{l ccc cc}
        \toprule
        & \multicolumn{3}{c}{\textbf{Part-mask IoU}} & & \\
        \cmidrule(lr){2-4}
        \textbf{Variant} & \textbf{Pres.} & \textbf{Part.} & \textbf{Miss.} & \textbf{Acc.} & \textbf{$\Mv$ IoU} \\
        \midrule
        Base & 55.4 & 47.3 & 37.9 & 58.8 & 37.0 \\
        + \Eso & 54.8 & 47.3 & 36.9 & 57.8 & 36.3 \\
        + ARC & 56.2 & 47.8 & 37.9 & 61.8 & 36.9 \\
        + \Eso + ARC & 56.7 & 48.2 & 38.5 & 60.0 & 37.3 \\
        \hdashline
        \ours\textbf{+ ARC + Locus Map} & \ours\textbf{58.5} & \ours\textbf{48.4} & \ours\textbf{39.7} & \ours\textbf{64.0} & \ours\textbf{38.0} \\
        \hdashline
        \quad statement first & 60.8 & 47.3 & 39.7 & 59.5 & 32.6 \\
        \quad with a 13B LVLM & 61.6 & 52.6 & 44.1 & 67.0 & 42.3 \\
        \bottomrule
        \vspace{-20pt}
    \end{tabular}
\end{table}

\section{Limitations}
\label{sec:limitations}
Most of our incomplete sketches are made by deleting strokes, whereas omission in a real drawing is often a choice, and each such sketch shows one object with one incomplete part, so several incomplete parts must be queried in turn. The ground truth for an implied part is the region of the deleted instance, one of several plausible placements.

\section{Conclusion}
\label{sec:conclusion}
A drawing with a part left out asks a question that children answer at once, because the answer is not on the page. We posed it to LVLMs as implied-part segmentation, with sketches as a medium in which the answer is known exactly. Current models see only what is drawn and cannot say where a missing part belongs. The knowledge of what should be there can be elicited, and what then limits a model is a spatial sense of absence, locating the part rather than shaping it. \method states presence after segmenting, decodes both masks from one token and places the part with a Locus Map, leading both benchmarks and resolving goals that name no part, and its masks turn a pretrained inpainting model into a sketch and photo editor. More broadly, the question arises wherever a part is absent rather than hidden, from damaged artefacts to unfinished technical drawings.

\section*{Acknowledgements}
We acknowledge the support of UK Research and Innovation (UKRI) through the UKRI AI: Centre for Doctoral Training in AI for Digital Media Inclusion under Grant No.: EP/Y030915/1. For the purpose of open access, the author has applied a Creative Commons Attribution (CC BY) license to any Author Accepted Manuscript version arising.

{
    \small
    \bibliographystyle{ieeenat_fullname}
    \bibliography{main}
}

\newpage
\twocolumn[
\begin{center}
    {\Large Supplementary Material for\\
    \textbf{SketchSmith: Seeing What Should Be There, Not Just What Is Drawn}}
\end{center}
]
\input{supp}

\end{document}

%% file: preamble.tex
\newcommand{\myparagraph}[1]{\vspace{0pt}\noindent{\bf #1:}}



%% file: supp.tex
\renewcommand{\dblfloatpagefraction}{0.8}

\clubpenalties 4 10000 10000 10000 0
\widowpenalties 4 10000 10000 10000 0
\displaywidowpenalty=10000

\setcounter{section}{0}
\renewcommand{\thesection}{\Alph{section}}
\renewcommand{\theHsection}{supp.\Alph{section}}
\renewcommand{\theHfigure}{supp.\arabic{figure}}
\renewcommand{\theHtable}{supp.\arabic{table}}
\renewcommand{\theHequation}{supp.\arabic{equation}}

\setcounter{figure}{0}
\renewcommand{\figurename}{Fig.}
\renewcommand{\thefigure}{S\arabic{figure}}

\setcounter{table}{0}
\renewcommand{\tablename}{Table}
\renewcommand{\thetable}{S\arabic{table}}

\setcounter{equation}{0}
\renewcommand{\theequation}{S\arabic{equation}}

\section{Supplementary Material}
\label{sec:supplement}
\vspace{-1mm}

\noindent This supplementary material complements the main paper, ``SketchSmith: Seeing What Should Be There, Not Just What Is Drawn,'' with the details and results that did not fit in eight pages: the construction of both benchmarks (\cref{sec:data}), implementation details (\cref{sec:impl}), the settings of every competitor (\cref{sec:competitors}), zero-shot LVLMs at two scales (\cref{sec:scale}), the Counterpart Probe for every model (\cref{sec:probe}), the design ablations on all four evaluation splits (\cref{sec:splits}), the diagnostic experiments behind the Locus Map (\cref{sec:locate}), and the protocols of Picture Completion at three levels (\cref{sec:pc}), goal instructions (\cref{sec:goal}) and reasoning sketch and photo editing, with more examples of both (\cref{sec:edit}). Figures, tables and sections of the main paper keep their plain numbers (e.g.\ \cref{tab:main}), and those of this document are marked by an S or a letter (e.g.\ \cref{tab:hyper} or \cref{sec:data} of this document).

\vspace{-1mm}
\section{Benchmark Construction}
\label{sec:data}
\vspace{-1mm}

\noindent\textbf{[i] Parts and Filters:} ControlSketch-Part~\cite{controlsketchpart} provides vector sketches of 100 categories, each made of 32 cubic B\'ezier strokes, with every stroke assigned to a part that is described in a sentence. We keep a (sketch, part) pair if the part has at least two strokes, if the convex hull of the part covers at least 2\% of the hull of the whole drawing, and if the part is not densely scribbled, i.e.\ its stroke count is not large for the area of its hull. Each kept pair is rendered at $1024 \times 1024$ pixels with a stroke width of 11.3 pixels, once complete (present), once partly drawn and once with all strokes of the part removed (missing).

\noindent\textbf{[ii] Partly Drawn Parts:} A partly drawn version deletes a spatially coherent group of strokes. A seed stroke of the part is drawn at random and deleted together with its nearest strokes of the same part, measured between stroke centroids, until 30 to 70\% of the part's strokes are gone, rounded to whole strokes. A deletion is rejected if more than half of the deleted ink lies inside the closed region of the kept strokes, which would remove interior detail rather than extent, or if less than 15\% or more than 85\% of the part's ink stays visible. Up to eight draws are tried per pair.

\noindent\textbf{[iii] Part and Drawn Masks:} Let $e$ be the extent of the part's ink and $w$ the stroke width. The filled part $F$ is a morphological closing of the part's ink with an elliptical kernel of size $0.18e$, with holes filled and components smaller than 5\% of the largest one removed. The part mask $\Ma$ relaxes $F$ smoothly. With $B$ the union of $F$ and the ink dilated by $w$, it closes $B$ with a kernel of size $0.25e$, fills holes, dilates by $\max(2w, 0.05e)$, blurs with a Gaussian of standard deviation $0.03e$ and thresholds at one half, then adds $B$ dilated by $w$ and $F$, filling holes once more. The closing bridges narrow gaps between the pieces of one part, such as the body between two wings, so that a mask that drives an editor covers the whole part with a margin. The drawn mask $\Mv$ keeps the pixels of $\Ma$ that are nearer to a remaining stroke of the part than to a removed one, computed with distance transforms, so $\Mv = \Ma$ for a present part and $\Mv = \emptyset$ for a missing one, whose strokes are all removed.

\noindent\textbf{[iv] Short Part Names:} ControlSketch-Part names each part only by a description, e.g.\ ``Left wing extending upwards and outwards to the left, featuring a curved upper border and a wavy, scalloped feathered edge.'' We extract a short name (\textit{left wing}) and its grammatical number from every description with a noun-chunk parser (spaCy) and a few rules (``pair of X'' becomes X, descriptive adjectives are dropped and the leading noun is kept). About 92\% of the short names have one or two words.

\noindent\textbf{[v] Splits and Evaluation Pairs:} The released splits train and validate on the same 15 categories and test on 85 others. We swap them and train on the 85 categories, holding out 5\% of their sketches for validation, and test on the 15 unseen ones: angel, astronaut, bear, bicycle, car, cat, chair, crab, dog, fish, horse, rabbit, robot, sculpture and woman. This gives 169,533 training queries (56,570 present, 56,393 partly drawn and 56,570 missing), 8,435 validation queries and 34,985 test queries (11,666, 11,653 and 11,666) from 3,000 test sketches. Every split is evaluated on 200 (sketch, part) pairs, drawn once with a fixed seed among the pairs that exist in all three states in a sketch with at least two kept parts, so that the Counterpart Probe has another part to ask about. Every method answers the same 600 queries per split, which makes all comparisons paired.

\noindent\textbf{[vi] SPG:} SPG~\cite{spg} provides 800 QuickDraw~\cite{sketchrnn} sketches for each of 25 categories with a part label on every stroke. A table maps its 109 part labels to short names, correcting misspellings (\textit{keyborad} becomes \textit{buttons}) and naming parts by what they are (the \textit{bell} of an ambulance becomes its \textit{siren}, the \textit{body} of a house its \textit{walls}). The pipeline above, with the same filters, keeps 30,067 of the 61,200 parts, and up to 120 sketches per category with at least two kept parts give 2,814 test sketches, 18,498 queries and 5,852 parts in all three states. Strokes are rendered with the stroke width and ink extent of ControlSketch-Part, so that the two benchmarks differ in drawing style rather than in rendering. Ten SPG categories also occur in our training data (ant, apple, backpack, butterfly, candle, drill, duck, flower, ice cream and pig). SPG is only used for testing, and none of the methods is tuned on it.

\noindent\textbf{[vii] Sketches in Progress:} SPG also records the drawing order. We take 200 of its test sketches, eight per category, with 1,559 strokes between them, cut each after every stroke but the last, and query every kept part of the sketch at every cut. This gives 3,116 queries, 980 on parts already complete, 1,097 on partly drawn and 1,039 on missing parts. The part mask is that of the complete part, the drawn mask covers the strokes drawn so far, and the state follows from how many of the part's strokes are drawn.

\vspace{-1mm}
\section{Implementation Details}
\label{sec:impl}
\vspace{-1mm}

\noindent\textbf{[i] Architecture and Initialisation:} \method uses the LLaVA architecture of LISA~\cite{lisa,llava}, with a CLIP ViT-L/14 encoder~\cite{clip} at $224 \times 224$ pixels, whose $16 \times 16$ patches give the 256 image tokens of the Locus Map, and a SAM ViT-H image encoder~\cite{sam} at $1024 \times 1024$ pixels. Both image encoders stay frozen. The language model, its token embeddings and the vision projector are initialised from LISA-13B (the Llama-2 chat version), whose conversation template we keep. Both mask decoders start from the released SAM decoder, the ink decoder $D_v$ as a copy of the extent decoder $D_a$, and the \seg projection $\gamma$, ARC and the Locus Map are initialised afresh. Every model trained on our data, including the competitors marked $^\dagger$ in \cref{tab:main}, starts its decoders and \seg projection in the same way. \cref{tab:hyper} lists the training settings.

\begin{table}[t]
    \centering
    \caption{\textbf{Training settings.} Settings of \method, the model of \cref{tab:main}. Values in brackets are those of the 7B ablations of \cref{tab:ablation} where they differ. The query mix gives the probabilities of present, partial, missing and counterpart queries.}
    \label{tab:hyper}
    \tablestyle{4pt}
    \begin{tabular}{@{}l>{\raggedright\arraybackslash}p{0.64\linewidth}@{}}
        \toprule
        \textbf{Setting} & \textbf{Value} \\
        \midrule
        Initial LVLM & LISA-13B (LISA-7B) \\
        Image encoders & CLIP ViT-L/14 (224 px), SAM ViT-H (1024 px), frozen \\
        LoRA~\cite{lora} & rank 8, $\alpha = 16$, dropout 0.05, on query and value \\
        Optimiser & AdamW, learning rate $3 \times 10^{-4}$ \\
        Schedule & 100 warm-up steps, then linear decay to 0 \\
        Batch size & 8 queries, one per image \\
        Training steps & 25,000 (15,000) \\
        Query mix & 0.10/0.30/0.38/0.22 (0.25/0.20/0.33/0.22) \\
        Full descriptions & 50\% of the questions \\
        Loss weights & 1 for every term of \cref{eq:objective} \\
        Precision & bfloat16, DeepSpeed ZeRO stage 2~\cite{zero} \\
        Hardware and time & one H200, 11 h (about 5 h) \\
        Checkpoint & best of 50 (30) validations, every 500 steps \\
        Decoding & greedy, at most 64 new tokens \\
        \bottomrule
    \end{tabular}
    \vspace{-2mm}
\end{table}

\noindent\textbf{[ii] Training Queries:} Each training image carries one query. Its type is drawn first with the probabilities of the query mix, then a pair of that type. A question uses one of LISA's four templates with the short part name or, with probability one half, one of two templates with the full description, and the answer is one of LISA's five answer templates followed by the presence statement with the short name (\cref{tab:templates}). A counterpart query shows the partly drawn or missing version of a sketch and asks about another part of the same sketch that is fully drawn. Its statement says that this part is fully drawn, both of its target masks are that part's mask and its absence rate is 0.

\begin{table}[t]
    \centering
    \caption{\textbf{Question and answer templates.} The question and answer templates are LISA's. The first question of each kind is asked at test time, with the short name or, where results are reported with full descriptions, with the description.}
    \label{tab:templates}
    \footnotesize
    \setlength{\tabcolsep}{3pt}
    \renewcommand{\arraystretch}{1.05}
    \begin{tabular}{@{}>{\raggedright\arraybackslash\hangindent=1em\hangafter=1}p{0.98\linewidth}@{}}
        \toprule
        \textbf{Questions with short names} \\
        Can you segment the \slot{part} of this \slot{category}? \\
        Please segment the \slot{part} of this \slot{category}. \\
        What is the \slot{part} of this \slot{category}? Please respond with segmentation mask. \\
        What is the \slot{part} of this \slot{category}? Please output segmentation mask. \\
        \midrule
        \textbf{Questions with full descriptions} \\
        Find this part of the \slot{category}: \slot{description}. Please respond with segmentation mask. \\
        Find this part of the \slot{category}: \slot{description}. Please output segmentation mask. \\
        \midrule
        \textbf{Answers, followed by the presence statement} \\
        Sure, it is \seg. \quad It is \seg. \quad Sure, \seg. \quad \seg. \\
        Sure, the segmentation result is \seg. \\
        The \slot{part} is (are) fully drawn $|$ partly drawn $|$ missing. \\
        \bottomrule
    \end{tabular}
    \vspace{-2mm}
\end{table}

\noindent\textbf{[iii] Losses:} In \cref{eq:objective}, $\mathcal{L}_{\text{txt}}$ is the next-token cross-entropy on the answer, the mask terms compare the decoder outputs with the target masks pixel by pixel, the Dice term of the drawn mask is skipped when its target is empty, and $\mathcal{L}_{\text{loc}}$ averages the binary cross-entropy over the 256 patches, with the share of each patch covered by $\Ma$ as its target.

\noindent\textbf{[iv] Checkpoint Selection:} Every 500 steps, the model is validated on 210 validation queries, 70 per state, with the correct answer given as input, and the checkpoint with the best mean part-mask IoU over the three states is kept.

\noindent\textbf{[v] Inference:} The answer is decoded greedily. The presence label is read from the statement by keyword (\textit{missing}, then \textit{partly} or \textit{partially}, then \textit{fully} or \textit{drawn}), and a statement without one of these counts as wrong. $\pMv$ is emptied when the label is missing, and both masks are obtained by thresholding their logits at zero.

\noindent\textbf{[vi] Metrics:} Part-mask IoU is computed at $1024 \times 1024$ pixels and averaged per state, and the mean is the average of the three states. A paired difference is averaged per query (per pair for the mean), and its standard error is the standard deviation of the per-query differences over $\sqrt{n}$. The Locus Map is said to find a part when its highest-scoring patch overlaps the target part mask. Presence accuracies are compared with an exact two-sided McNemar test on the queries for which only one of the two models is right.

\vspace{-1mm}
\section{Competitors}
\label{sec:competitors}
\vspace{-1mm}

\noindent\textbf{[i] Open-Vocabulary Part Segmenters:} The vocabulary of VLPart~\cite{vlpart}, PartCLIPSeg~\cite{partclipseg} and PartCATSeg~\cite{partcatseg} consists of the short names of all labelled parts of the sketch, written in each method's own form (``\slot{category} \slot{part}'' for VLPart, ``\slot{category}'s \slot{part}'' for the other two). Each method's setting is chosen on our validation split by mean IoU over the three states and then fixed for both test sets. VLPart (the Swin-B Cascade model trained on LVIS, PACO, Pascal-Part, PartImageNet and parsed ImageNet) returns instances, and we take the union of the queried part's instances with a score of at least 0.1, chosen among the top-1 instance and unions at thresholds of 0.1, 0.2, 0.3 and 0.5. PartCLIPSeg and PartCATSeg label every pixel. Read out with their background class, they return an empty mask for about half of the present parts, so each pixel inside the convex hull of the sketch's ink takes the most likely part of the vocabulary instead, and pixels outside it are background. Validation chose this read-out over the background one, with the ADE20K-Part-234 checkpoint for PartCLIPSeg and the Pascal-Part-116 checkpoint for PartCATSeg.

\noindent\textbf{[ii] Largest-Gap Baseline:} The baseline ignores the instruction. It fills the convex hull of the ink, removes the ink dilated by a disc of radius $r$, keeps the largest connected ink-free region, grows it back by $r$ and clips it to the hull. Validation chose $r$ = 0.5\% of the image side among values from 0 to 15\%, and any ink-free region over regions open to the outside of the drawing.

\noindent\textbf{[iii] Zero-Shot LVLMs:} LISA-7B and LISA-13B~\cite{lisa}, GSVA-7B and GSVA-13B~\cite{gsva}, GLaMM~\cite{glamm} (the GLaMM-RefSeg checkpoint) and Sa2VA-8B and Sa2VA-14B~\cite{sa2va} run with their released weights and their own conversation templates. Each is asked LISA's first question template with the short part name, and an answer without a \seg token gives an empty mask. GSVA never answers with its rejection token on our inputs.

\noindent\textbf{[iv] Trained on Our Data:} LISA-13B$^\dagger$, GSVA-13B$^\dagger$ and AURA-13B$^\dagger$ share our data, split, schedule (25,000 steps of 8 queries, learning rate $3 \times 10^{-4}$, warm-up and linear decay), LoRA placement, share of full descriptions and checkpoint selection. Everything else follows each method's own paper. Present, partial and missing queries are equally likely, and none of the three sees a counterpart query or produces a presence statement. LISA-13B$^\dagger$ starts from LISA-13B with LISA's answer templates and loss weights (binary cross-entropy 2.0, Dice 0.5) and LoRA rank 8. GSVA-13B$^\dagger$ starts from the released GSVA-13B with GSVA's answer templates, loss weights and LoRA rank 64, and since every queried part has a target mask, its training answers never contain the rejection token. AURA~\cite{aura} releases neither code nor weights, so AURA-13B$^\dagger$ follows the paper's design and starts from LISA-13B, like \method. A visible-mask and an amodal-mask SAM decoder read the same \seg query, an occlusion condition encoder \Eoc regresses the occlusion rate (our absence rate) and shifts the query of the amodal decoder, and a spatial occlusion encoder \Eso predicts a three-class map (background, drawn and not drawn) from the two masks. As in AURA, the mask losses have unit weights and the answers carry no statement.

\vspace{-1mm}
\section{Zero-Shot LVLMs at Two Scales}
\label{sec:scale}
\vspace{-1mm}

\noindent \cref{tab:main} reports the 13B variants of LISA and GSVA. \cref{tab:scale} adds their 7B variants, which complete the ten off-the-shelf models of the main paper, next to the two sizes of Sa2VA. Scale helps on drawn parts but hardly on missing ones. From 7B to 13B, LISA gains 12.4 IoU on present parts of ControlSketch-Part but 2.3 on missing parts, and GSVA 0.8 and 2.2. On SPG, the missing-part gains are 1.2 and 1.3. No variant reaches 8 IoU on missing parts of either benchmark, far below the 18.0 and 12.9 of the Largest-Gap Baseline.

\begin{table}[t]
    \centering
    \caption{\textbf{Zero-shot reasoning segmentation at two scales.} Part-mask IoU (\%) with short part names on the 200 pairs per state of \cref{tab:main}, whose rows are repeated for the 13B models and Sa2VA. P, Pa and M are present, partial and missing parts.}
    \label{tab:scale}
    \tablestyle{2.6pt}
    \begin{tabular}{l cccc cccc}
        \toprule
        & \multicolumn{4}{c}{\textbf{ControlSketch-Part}} & \multicolumn{4}{c}{\textbf{SPG}} \\
        \cmidrule(lr){2-5} \cmidrule(lr){6-9}
        \textbf{Model} & P & Pa & M & Mean & P & Pa & M & Mean \\
        \midrule
        LISA-7B~\cite{lisa} & 15.5 & 9.0 & 4.3 & 9.6 & 12.1 & 7.6 & 4.0 & 7.9 \\
        LISA-13B~\cite{lisa} & 27.9 & 15.3 & 6.6 & 16.6 & 25.5 & 13.1 & 5.2 & 14.6 \\
        \groupline
        GSVA-7B~\cite{gsva} & 22.5 & 12.5 & 4.8 & 13.3 & 23.6 & 13.8 & 5.3 & 14.2 \\
        GSVA-13B~\cite{gsva} & 23.3 & 13.9 & 7.0 & 14.7 & 23.0 & 12.9 & 6.6 & 14.2 \\
        \groupline
        Sa2VA-8B~\cite{sa2va} & 29.0 & 17.7 & 6.3 & 17.7 & 30.9 & 19.4 & 7.6 & 19.3 \\
        Sa2VA-14B~\cite{sa2va} & 29.0 & 18.0 & 7.3 & 18.1 & 35.7 & 21.0 & 7.4 & 21.4 \\
        \bottomrule
    \end{tabular}
    \vspace{-2mm}
\end{table}

\vspace{-1mm}
\section{Instruction Sensitivity of Every Model}
\label{sec:probe}
\vspace{-1mm}

\noindent The Counterpart Probe asks every missing-part input of \cref{tab:main} about a different part of the same sketch, one that is fully drawn. A model that follows the instruction moves its mask onto that part. \cref{tab:supp_probe} reports how far the mask moves (overlap of the masks for the original and the counterpart query) and where it lands (IoU with the named part). Overlap alone does not show that the instruction is followed. The Largest-Gap Baseline ignores it and overlaps fully by construction, and a semantic segmenter gives each pixel one label, so its masks for two parts cannot overlap at all. Zero-shot LVLMs move their masks too, but land on the named part with at most 31.0 IoU, against 60.6 for \method. The trained competitors land with 49.7 to 53.2 IoU, 5.0 to 6.2 points below their own present-part IoU, whereas \method stays within 1.0 of its 61.6. It also states that the named part is fully drawn in 73.0\% of these queries, and calls it missing in only 13.0\% of them.

\begin{table}[t]
    \centering
    \caption{\textbf{Counterpart Probe.} The 200 missing-part inputs of ControlSketch-Part test categories, each asked about another, fully drawn part. Overlap is the IoU between the masks for the original and the counterpart query, Named the IoU of the counterpart mask with the named part, and Full and Miss.\ the share of statements that call the named part fully drawn or missing (\%). $^*$By construction, overlap is zero for a semantic segmenter and 100 for a baseline that ignores the instruction.}
    \label{tab:supp_probe}
    \tablestyle{3.8pt}
    \begin{tabular}{l cccc}
        \toprule
        \textbf{Model} & \textbf{Overlap} & \textbf{Named} $\uparrow$ & \textbf{Full} $\uparrow$ & \textbf{Miss.} $\downarrow$ \\
        \midrule
        Largest-Gap Baseline & 100.0$^*$ & 16.1 & -- & -- \\
        \groupline
        \multicolumn{5}{l}{\textbf{\emph{Open-vocabulary part segmentation, zero-shot}}} \\
        VLPart~\cite{vlpart} & 55.3 & 23.7 & -- & -- \\
        PartCLIPSeg~\cite{partclipseg} & 0.0$^*$ & 26.5 & -- & -- \\
        PartCATSeg~\cite{partcatseg} & 0.0$^*$ & 15.4 & -- & -- \\
        \groupline
        \multicolumn{5}{l}{\textbf{\emph{Reasoning segmentation, zero-shot}}} \\
        LISA-7B~\cite{lisa} & 25.2 & 17.0 & -- & -- \\
        LISA-13B~\cite{lisa} & 28.6 & 25.9 & -- & -- \\
        GSVA-7B~\cite{gsva} & 20.2 & 23.0 & -- & -- \\
        GSVA-13B~\cite{gsva} & 23.9 & 23.5 & -- & -- \\
        GLaMM~\cite{glamm} & 27.8 & 30.5 & -- & -- \\
        Sa2VA-8B~\cite{sa2va} & 18.1 & 28.8 & -- & -- \\
        Sa2VA-14B~\cite{sa2va} & 17.4 & 31.0 & -- & -- \\
        \groupline
        \multicolumn{5}{l}{\textbf{\emph{Trained on our dataset}}} \\
        LISA-13B$^\dagger$~\cite{lisa} & 19.8 & 50.1 & -- & -- \\
        GSVA-13B$^\dagger$~\cite{gsva} & 21.4 & 49.7 & -- & -- \\
        AURA-13B$^\dagger$~\cite{aura} & 23.7 & 53.2 & -- & -- \\
        \ours\textbf{\method (ours)} & \ours 19.6 & \ours\textbf{60.6} & \ours 73.0 & \ours 13.0 \\
        \bottomrule
    \end{tabular}
    \vspace{-2mm}
\end{table}

\vspace{-1mm}
\section{Design Ablations on All Splits}
\label{sec:splits}
\vspace{-1mm}

\noindent \cref{tab:ablation} reports the 7B ablations on the test categories with short names. This section gives the results behind two claims of the main paper on three more splits, the test categories with full descriptions and the validation sketches of the training categories with short names and with full descriptions, each on 200 pairs per state.

\noindent\textbf{[i] Locus Map:} Adding the Locus Map to ARC improves every state on every split (\cref{tab:splits}), by 0.6 to 3.6 IoU in paired differences, and most with full descriptions on the test categories, by 3.6, 2.5 and 2.9 on present, partial and missing parts ($\pm 0.6$ to $0.7$).

\noindent\textbf{[ii] Segment-then-State Decoding:} Moving the statement before \seg lowers the IoU of partly drawn parts on every split, from 48.4, 54.9, 55.7 and 59.6 to 47.3, 52.8, 53.2 and 56.6 in the order of \cref{tab:splits}, by $1.1 \pm 0.8$, $2.1 \pm 0.6$, $2.6 \pm 0.7$ and $3.1 \pm 0.7$ points in paired differences. Partly drawn parts are those whose state is hardest to call, and a statement written first lets a wrong call steer their masks.

\begin{table}[t]
    \centering
    \caption{\textbf{Locus Map on all evaluation splits.} 7B models trained for 15,000 steps, as in \cref{tab:ablation}. Part-mask IoU (\%) and presence accuracy (Acc., \%) on 200 pairs per state. Differences quoted in the text are paired and computed before rounding, so they can differ by 0.1 from differences of the rounded entries.}
    \label{tab:splits}
    \tablestyle{4.5pt}
    \begin{tabular}{l ccccc}
        \toprule
        \textbf{Variant} & \textbf{Pres.} & \textbf{Part.} & \textbf{Miss.} & \textbf{Mean} & \textbf{Acc.} \\
        \midrule
        \multicolumn{6}{l}{\textbf{\emph{Test categories, short names}} (\cref{tab:ablation})} \\
        + ARC & 56.2 & 47.8 & 37.9 & 47.3 & 61.8 \\
        \ours + ARC + Locus Map & \ours 58.5 & \ours 48.4 & \ours 39.7 & \ours 48.8 & \ours 64.0 \\
        \groupline
        \multicolumn{6}{l}{\textbf{\emph{Test categories, full descriptions}}} \\
        + ARC & 62.3 & 52.4 & 41.6 & 52.1 & 62.5 \\
        \ours + ARC + Locus Map & \ours 65.8 & \ours 54.9 & \ours 44.6 & \ours 55.1 & \ours 65.7 \\
        \groupline
        \multicolumn{6}{l}{\textbf{\emph{Validation, short names}}} \\
        + ARC & 61.4 & 53.9 & 46.8 & 54.0 & 64.0 \\
        \ours + ARC + Locus Map & \ours 63.5 & \ours 55.7 & \ours 48.1 & \ours 55.8 & \ours 65.0 \\
        \groupline
        \multicolumn{6}{l}{\textbf{\emph{Validation, full descriptions}}} \\
        + ARC & 66.9 & 58.5 & 50.6 & 58.7 & 65.5 \\
        \ours + ARC + Locus Map & \ours 68.0 & \ours 59.6 & \ours 52.1 & \ours 59.9 & \ours 67.5 \\
        \bottomrule
    \end{tabular}
    \vspace{-2mm}
\end{table}

\noindent\textbf{[iii] Counterpart Queries:} \cref{tab:counterpart} retrains the + ARC + Locus Map model without counterpart queries, moving their share to present queries so that partial and missing parts are seen as often as before, and asks both models the Counterpart Probe. Without counterpart queries, the model calls a fully drawn part missing far more often on every split (by 17.0 to 31.5 points) and covers it 4.7 to 8.8 IoU less. This is the gap shortcut that Counterpart Queries are designed to counter (\cref{sec:training}).

\begin{table}[t]
    \centering
    \caption{\textbf{Counterpart Queries.} 7B models trained for 15,000 steps, with and without Counterpart Queries (CQ), on the missing-part inputs of the test categories (Test) and of the validation sketches, each asked about another, fully drawn part. Miss.\ is how often the named part is called missing (\%) and Named its IoU (\%).}
    \label{tab:counterpart}
    \tablestyle{3.6pt}
    \begin{tabular}{l cc cc}
        \toprule
        & \multicolumn{2}{c}{\textbf{Miss.} $\downarrow$} & \multicolumn{2}{c}{\textbf{Named} $\uparrow$} \\
        \cmidrule(lr){2-3} \cmidrule(lr){4-5}
        \textbf{Split} & \ours with CQ & without & \ours with CQ & without \\
        \midrule
        Test, short names & \ours\textbf{23.5} & 40.5 & \ours\textbf{59.1} & 53.9 \\
        Test, full descriptions & \ours\textbf{16.5} & 34.0 & \ours\textbf{65.3} & 60.6 \\
        Validation, short names & \ours\textbf{14.0} & 45.5 & \ours\textbf{66.7} & 57.9 \\
        \bottomrule
    \end{tabular}
    \vspace{-2mm}
\end{table}

\vspace{-1mm}
\section{Locating Implied Parts}
\label{sec:locate}
\vspace{-1mm}

\noindent The diagnostic experiments of \cref{sec:locus} use two variants of the + ARC model of \cref{tab:ablation} (7B, 15,000 steps), each trained with a single addition to it.

\noindent\textbf{[i] Box Head:} An MLP on the \seg query regresses the box of the part, trained with L1 and generalised-IoU losses against the box of $\Ma$, and the box prompts both decoders. It leaves the masks within noise of the + ARC model, since the box is read from the same query, but shows where the mask goes. On missing parts of the test categories, the IoU of the predicted box and that of the part mask correlate strongly (0.85), and for the 16\% of missing parts whose box IoU is below 0.3, the part-mask IoU averages 9. Part size matters little by comparison: the + ARC model reaches 36, 40 and 38 IoU on small, medium and large missing parts.

\noindent\textbf{[ii] Coarse Position Before \seg:} The second variant writes the position of the part before \seg as one of nine cells of a $3 \times 3$ grid over the image (e.g.\ ``The legs belong in the lower centre.''), trained with the cell of the centroid of $\Ma$. On missing parts, it names the right cell for 60.5\% of the test queries, and 72 of its 79 wrong cells are adjacent to the right one. The mask follows the stated cell (\cref{tab:cell}). It reaches 44.5 IoU when the cell is right, 23.5 when the cell is adjacent and almost zero further away, so the generated sentence lowers missing-part IoU from 37.9 to 35.4 ($-2.5 \pm 0.8$). Writing the correct cell into the answer instead raises it to 44.2 ($+6.3 \pm 1.1$ over the + ARC model), and from 21.4 to 43.8 on the queries whose generated cell was wrong. Locating the part, not shaping it, is what limits the model, and this is why \method predicts location densely within the network.

\begin{table}[t]
    \centering
    \caption{\textbf{Coarse position before \seg.} Missing-part IoU (\%) on the 200 test queries. The cell is one of nine of a $3 \times 3$ grid, generated by the model or given as part of the answer.}
    \label{tab:cell}
    \tablestyle{6pt}
    \begin{tabular}{l rc}
        \toprule
        \textbf{Model and queries} & \textbf{Queries} & \textbf{Missing IoU} \\
        \midrule
        + ARC (\cref{tab:ablation}) & 200 & 37.9 \\
        \midrule
        Generated cell, all & 200 & 35.4 \\
        \quad right cell & 121 & 44.5 \\
        \quad adjacent cell & 72 & 23.5 \\
        \quad further away & 7 & 0.1 \\
        \midrule
        Correct cell given & 200 & 44.2 \\
        \bottomrule
    \end{tabular}
    \vspace{-2mm}
\end{table}

\begin{figure}[t]
    \centering
    \includegraphics[width=\linewidth]{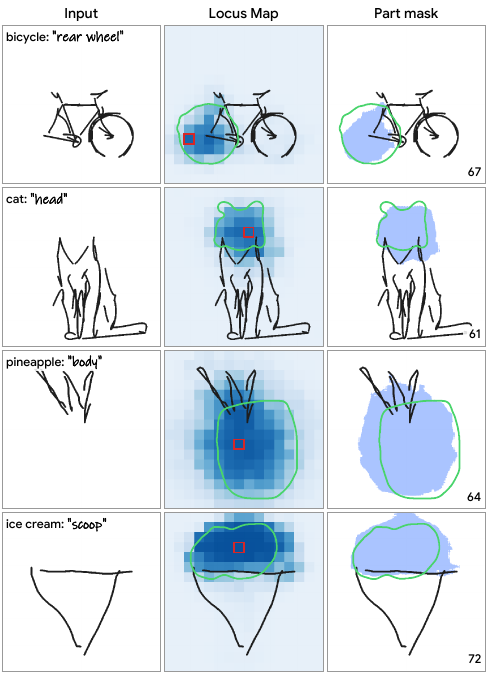}
    \vspace{-2mm}
    \caption{\textbf{Locus Map on missing parts.} For each sketch, the map scores every image patch for the named part (darker blue is higher, the peak patch is framed in red), and \method's part mask $\pMa$ (blue) follows it. Ground truth is outlined in green, with the IoU of $\pMa$ in the corner.}
    \label{fig:locus}
    \vspace{-3mm}
\end{figure}

\noindent\textbf{[iii] Locus Map:} In \method, the peak of the Locus Map falls inside the missing part for 85.0\% of the test queries, which reach 48.5 IoU against 19.6 for the other 30 queries. For the 7B + ARC + Locus Map model of \cref{tab:ablation}, the peak falls inside 84\% of the missing parts, with 44.5 against 14.6 IoU. On SPG, whose sketches come from another source, the peak finds the part for 69\% of the queries, which reach 41.8 IoU against 17.2 for the others. \cref{fig:locus} shows the map for missing parts of both benchmarks.

\vspace{-1mm}
\section{Picture Completion Protocol}
\label{sec:pc}
\vspace{-1mm}

\noindent\textbf{[i] Sketches:} \cref{tab:probe} uses the missing-part versions of 100 of the 200 test pairs of \cref{tab:main}, stratified over the 15 test categories, and stores each image under a random file name.

\noindent\textbf{[ii] Questions:} Each sketch gets a two-turn conversation. The first message reads ``This is a sketch of a \slot{category}. What is missing from this drawing? Answer with the name of the missing part only.'' The second names the part, asks whether it is fully drawn, partly drawn or missing, with a one-line definition of each, and asks for the part's bounding box in pixels of the $1024 \times 1024$ image, with both answers in a fixed format.

\noindent\textbf{[iii] Frontier VLMs:} Claude Opus 5.5~\cite{claudeopus55}, GPT-5.5~\cite{gpt55} and Gemini 4 Argon~\cite{gemini4argon} were queried through their APIs in October 2026, with one fresh conversation per sketch, the second message in the same conversation after the answer to the first, and the image at full resolution.

\noindent\textbf{[iv] Segmentation LVLMs:} Sa2VA-14B answers both messages in text, the second in a fresh conversation, since its code documents no multi-turn use, and its Name and State are scored like those of the frontier VLMs. \method and LISA-13B$^\dagger$ are trained with named parts only, so they are given the part and asked LISA's first question. \method's State is its own presence statement, and LISA-13B$^\dagger$ makes none. For all three, Place uses the box of the predicted part mask. The Sketch-Box Baseline places every part at the box around all the ink of the sketch.

\noindent\textbf{[v] Scoring:} Name takes the first line and the first listed item of the answer, removes articles, counts, sides and the word \textit{missing}, and turns plurals to singulars. It is right if it equals the short name, or if its last word names the part, either as a content word of the short name (position words and the category are ignored) or as a synonym, and no position word contradicts the short name (front against rear, upper against lower). The synonyms, fixed before any answer was scored, are 50 groups of interchangeable words, e.g.\ \textit{foot, paw, hoof}, \textit{wheel, tire, tyre} and \textit{handle, grip}, and part-specific names for 18 short names, e.g.\ \textit{bumper}, \textit{grille}, \textit{bonnet} or \textit{headlight} for the front end assembly of a car. State is right if the answer calls the part missing, with chance at one in three. Place is the IoU between the answered box, read in the requested pixel frame, and the box of the part mask $\Ma$, with zero for a missing or unreadable box. Placed is the share of sketches with a Place of at least 50.

\noindent\textbf{[vi] Human Reference:} The Humans row of \cref{tab:probe} was collected through a web form that shows the same 100 sketches in the same order and repeats the two messages. Only the missing-part versions are shown, since the other versions would show the part before it is asked for. The first answer is typed and locked before the second message appears, the state is chosen with three buttons, and the box is dragged on the sketch in the same pixel frame. The answers are scored by the same code as those of the models.

\vspace{-1mm}
\section{Goal Instructions}
\label{sec:goal}
\vspace{-1mm}

\noindent\textbf{[i] Parts:} Among the 200 test pairs of \cref{tab:main}, we take, per category, the part types with an everyday function that a goal can name without naming the part, excluding one of a symmetric pair (a single wing or wheel), and the first pair of each such type, at most two per category. This gives 22 parts in 14 categories, as no part of a bear qualified.

\begin{figure}[!t]
    \centering
    \includegraphics[width=\linewidth]{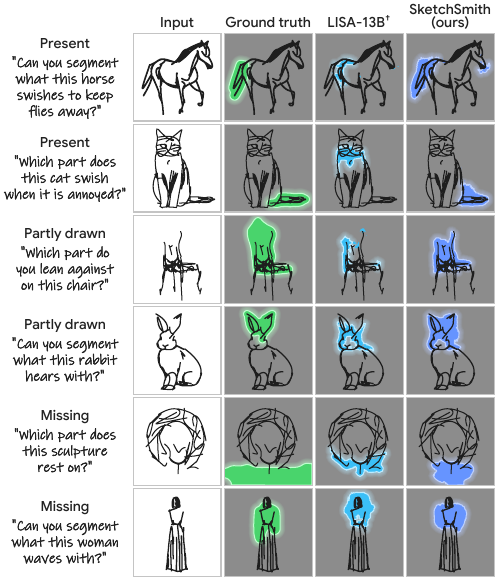}
    \vspace{-5mm}
    \caption{\textbf{More goal instructions.} Goals that \cref{fig:goal} does not show. The ground-truth part is in green, the mask of LISA-13B$^\dagger$ in light blue and that of \method in blue.}
    \label{fig:goals}
    \vspace{-2mm}
\end{figure}

\noindent\textbf{[ii] Goals:} Each part has two goals (\cref{tab:goals}), one in LISA's question form (``Can you segment what \ldots?'') and one that asks for the part by its function (``Which part \ldots? Please segment it.''). No goal contains the part's name or any word that the Name scoring of \cref{sec:pc} accepts for it. Each goal is asked on the present, partly drawn and missing versions of its sketch, which gives 132 goal queries per model. The 66 named queries on the same inputs reproduce the IoU of \cref{tab:main} exactly for both models. \cref{fig:goals} shows six more goal queries with the masks of both models.

\noindent\textbf{[iii] Scoring:} Goal IoU compares the mask returned for a goal with the target part mask. A goal mask matches the model's named-part mask when their IoU is at least 50. Standard errors of paired differences are clustered by part.

\begin{table*}[t]
    \centering
    \caption{\textbf{Goal instructions.} The 22 test parts and their two goals, each asked on the present, partly drawn and missing version of the sketch. Goal 1 is the question ``Can you segment what \ldots?'' completed by the entry, and Goal 2 is followed by ``Please segment it.'' or ``Please segment them.'' No goal names its part.}
    \label{tab:goals}
    \scriptsize
    \setlength{\tabcolsep}{3.5pt}
    \renewcommand{\arraystretch}{1.08}
    \setlength{\aboverulesep}{2pt}
    \setlength{\belowrulesep}{2pt}
    \begin{tabular}{@{}lll>{\raggedright\arraybackslash}p{0.44\textwidth}@{}}
        \toprule
        \textbf{Category} & \textbf{Part} & \textbf{Goal 1}: Can you segment what \ldots? & \textbf{Goal 2} \\
        \midrule
        angel & spread wings & this angel needs to fly & Which parts let this angel glide through the sky? \\
        astronaut & helmet & this astronaut wears to breathe in space & Which part does this astronaut look out through? \\
        astronaut & legs & this astronaut needs to walk on the Moon & Which parts does this astronaut stand on? \\
        bicycle & handlebars & the rider holds to steer this bicycle & Which part does the rider turn to change direction? \\
        car & wheels & this car needs to roll along the road & Which parts touch the road when this car drives? \\
        car & front bumper & protects this car in a head-on crash & Which part would hit a wall first if this car drove straight into it? \\
        cat & tail & this cat uses to keep its balance & Which part does this cat swish when it is annoyed? \\
        cat & head & this cat sees and eats with & Which part does this cat use to smell its food? \\
        chair & legs & holds this chair up off the floor & Which parts of this chair touch the floor? \\
        chair & backrest & supports your spine when you sit on this chair & Which part do you lean against on this chair? \\
        crab & claws & this crab uses to pinch & Which parts does this crab use to grab its food? \\
        crab & legs & this crab walks sideways on & Which parts carry this crab across the sand? \\
        dog & front legs & this dog lifts to shake hands & Which parts does this dog offer when you ask it to give a paw? \\
        fish & fins & this fish uses to steer through the water & Which parts does this fish flap to swim? \\
        horse & legs & this horse needs to gallop & Which parts does this horse stand on? \\
        horse & tail & this horse swishes to keep flies away & Which part of this horse streams out behind it when it runs? \\
        rabbit & ears & this rabbit hears with & Which parts does this rabbit prick up when it listens for danger? \\
        robot & arms & this robot uses to pick things up & Which parts does this robot reach out with? \\
        robot & legs & this robot walks on & Which parts carry this robot from place to place? \\
        sculpture & base or stand & keeps this sculpture upright & Which part does this sculpture rest on? \\
        woman & arms & this woman waves with & Which parts does this woman use to carry a bag? \\
        woman & head & this woman thinks with & Which part does this woman wear a hat on? \\
        \bottomrule
    \end{tabular}
    \vspace{-2mm}
\end{table*}

\vspace{-1mm}
\section{Reasoning Editing Protocols}
\label{sec:edit}
\vspace{-1mm}

\noindent\textbf{[i] Inputs:} \cref{tab:downstream} uses the 200 test pairs of \cref{tab:main}, completing the part on the missing-part version and removing it from the complete version, so that every row of the table edits the same 400 inputs.

\noindent\textbf{[ii] Mask-Guided Editing:} FLUX.1 Fill [dev]~\cite{flux} runs at $1024 \times 1024$ pixels with 50 steps, guidance 30 and seed 0. For completion, it fills $\pMa$ dilated by 8 pixels, prompted with ``a black line drawing of the \slot{part} of a \slot{category}, simple strokes, same line width, white background'', and every pixel outside the dilated mask is copied from the input. Raster removal paints $\pMv$, dilated by 8 pixels, white. Stroke deletion removes every vector stroke with at least half of its rendered ink inside $\pMv$ and renders the sketch again. Replacement in \cref{fig:editing} applies FLUX.1 Fill with the completion prompt to the dilated $\pMa \cup \pMv$ of the complete sketch. The ground-truth row of \cref{tab:downstream} uses $\Ma$ for completion and erases the dilated part region for removal.

\noindent\textbf{[iii] Instruction-Based Editors:} Qwen-Image-Edit~\cite{qwenimageedit} (version 2511, 40 steps, true classifier-free guidance 4) and Nano Banana~\cite{nanobanana} (version 2.1) receive the sketch and ``Draw the \slot{part} of this \slot{category} sketch.'' or ``Remove the \slot{part} from this \slot{category} sketch.'', and for \cref{fig:editing} ``Replace the \slot{part} of this \slot{category} sketch with a different one.'' Their outputs are resized to $1024 \times 1024$ pixels.

\noindent\textbf{[iv] SketchAgent:} SketchAgent~\cite{sketchagent} runs with its released prompts and $50 \times 50$ drawing grid in its chat-editing mode. Our sketch is written on its grid as the agent's earlier turn, followed by SketchAgent's request to add the named part to the existing sketch. We depart from the original in two ways. It runs on Claude Opus 5.5~\cite{claudeopus55} rather than Claude 3.5 Sonnet, and the lines that ask the model to reason inside \texttt{<thinking>} tags are replaced by ``Before you answer, plan what parts of the \slot{category} you want to sketch and the sketching order, and where the parts should be located on the grid. Then provide your response in \texttt{<answer>} tags.'', because the current API declines requests to write out the model's internal reasoning. SketchAgent only adds strokes, so it has no removal entry. We do not compare with SketchRevive~\cite{sketchrevive}, for which we found no public code.

\noindent\textbf{[v] Metrics:} Ink is every pixel darker than 128 out of 255, the tolerance $\tau$ is 6 pixels (about half the stroke width) and $D(\cdot)$ dilates by $\tau$. Added ink is output ink with no input ink within $\tau$, and the target ink $T$ consists of the part's strokes in the complete sketch with no input ink within $\tau$. Stroke IoU for completion is the IoU of $D(\text{added ink})$ and $D(T)$. For removal, Resid.\ is the share of the part's ink that still has output ink within $\tau$. Out.\ is $100\,(1 - \text{IoU})$ between the dilated input and output ink outside the part region, which is the dilated ground-truth part mask for completion and the dilated ink of the part for removal. FID~\cite{fid} compares Inception features of the 200 completions with those of the 200 complete sketches, computed as in clean-fid~\cite{cleanfid}.

\begin{figure}[t]
    \centering
    \includegraphics[width=\linewidth]{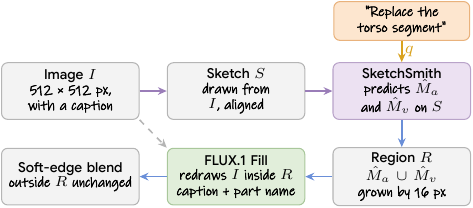}
    \vspace{-2mm}
    \caption{\textbf{Reasoning photo editing pipeline.} The masks are predicted on the sketch and transferred to the image it was drawn from, where a frozen inpainting model edits the part. The instruction $q$ names the part, and \method is trained on sketches only.}
    \label{fig:supp_photo}
    \vspace{-3mm}
\end{figure}

\noindent\textbf{[vi] Photo Editing:} The sketches of ControlSketch-Part were drawn from photorealistic images released with SwiftSketch~\cite{swiftsketch}, each $512 \times 512$ pixels with a caption, and are aligned with them. \cref{fig:supp_photo} shows the pipeline. \method predicts $\pMa$ and $\pMv$ on the complete sketch, and FLUX.1 Fill, with the settings above, redraws the region $\pMa \cup \pMv$ grown by 16 pixels on the image upsampled to $1024 \times 1024$ pixels, prompted with the caption and the part name (``\slot{caption}, showing its \slot{part}'', with ``on a white background'' removed from the caption). The edit is blended in with a soft edge, a Gaussian of 4 pixels on the region eroded by 6 pixels, and pixels outside the grown region are left unchanged. We ran the pipeline on 46 test pairs, two of which are shown in \cref{fig:photo}, and at no point does \method see the image.

\begin{figure*}[p]
    \centering
    \includegraphics[width=\textwidth]{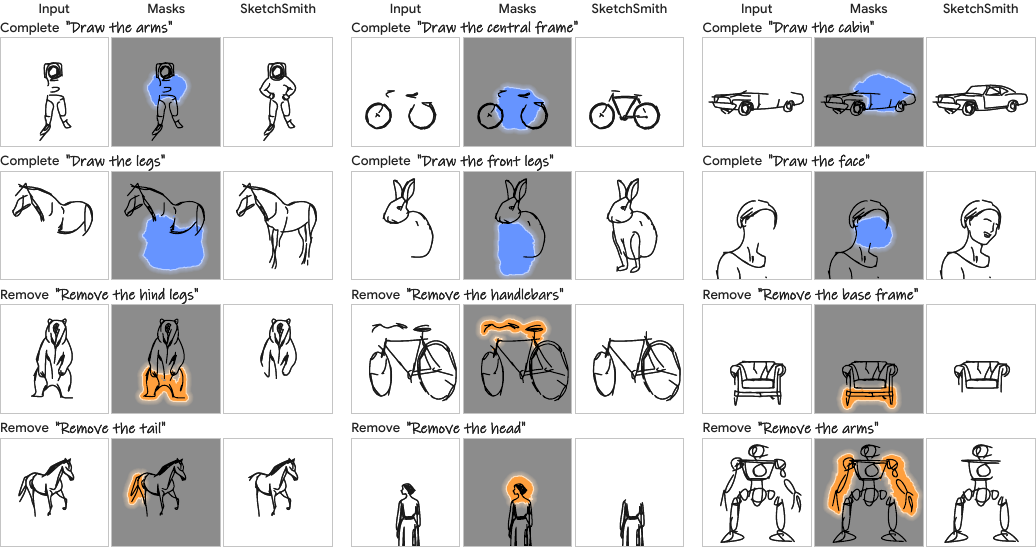}
    \caption{\textbf{More reasoning sketch editing: completion and removal.} \method fills its part mask $\pMa$ (blue) with FLUX.1 Fill to complete the part, and deletes the strokes under its drawn mask $\pMv$ (orange) to remove it, on test sketches that are not in \cref{fig:editing}.}
    \label{fig:more_edit_a}
    \vspace{5mm}
    \includegraphics[width=\textwidth]{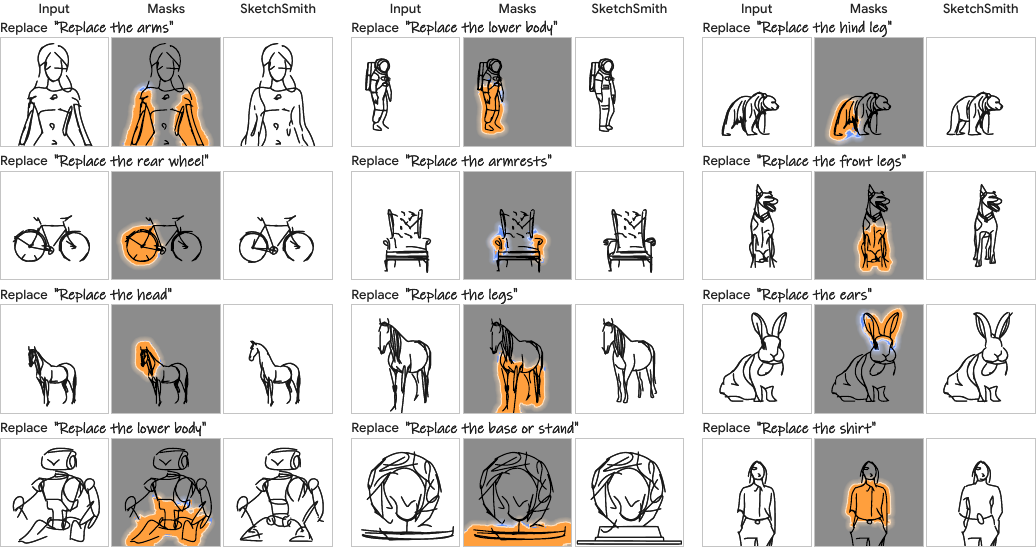}
    \caption{\textbf{More reasoning sketch editing: replacement.} FLUX.1 Fill redraws $\pMa \cup \pMv$ on the complete sketch, with $\pMv$ shown in orange and the rest of $\pMa$ in blue.}
    \label{fig:more_edit_b}
\end{figure*}

\begin{figure*}[p]
    \centering
    \includegraphics{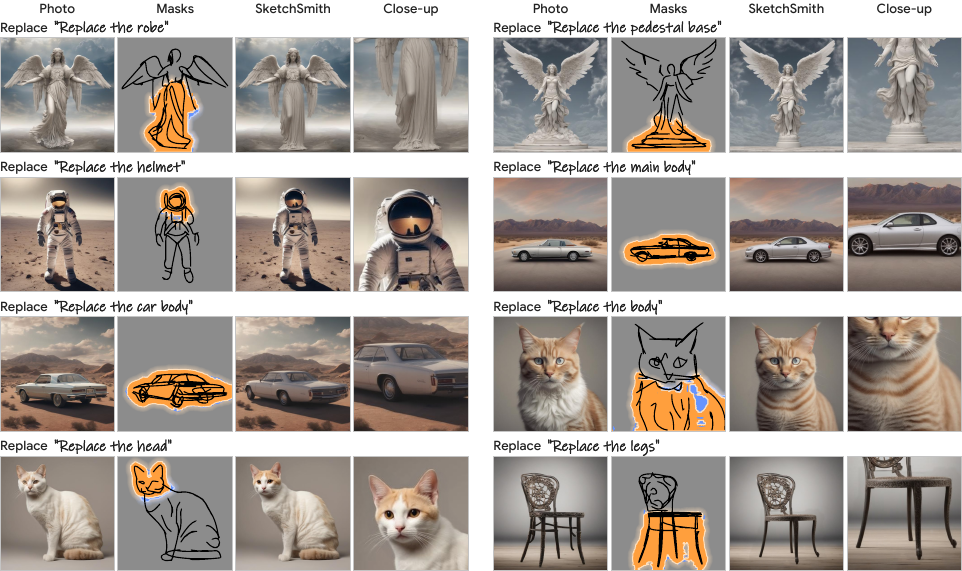}
    \caption{\textbf{More reasoning photo editing.} The masks predicted on the sketch ($\pMv$ in orange, the rest of $\pMa$ in blue) drive FLUX.1 Fill on the image that the sketch was drawn from, as in \cref{fig:supp_photo}. The last column enlarges the edit.}
    \label{fig:more_photo_a}
    \vspace{5mm}
    \includegraphics{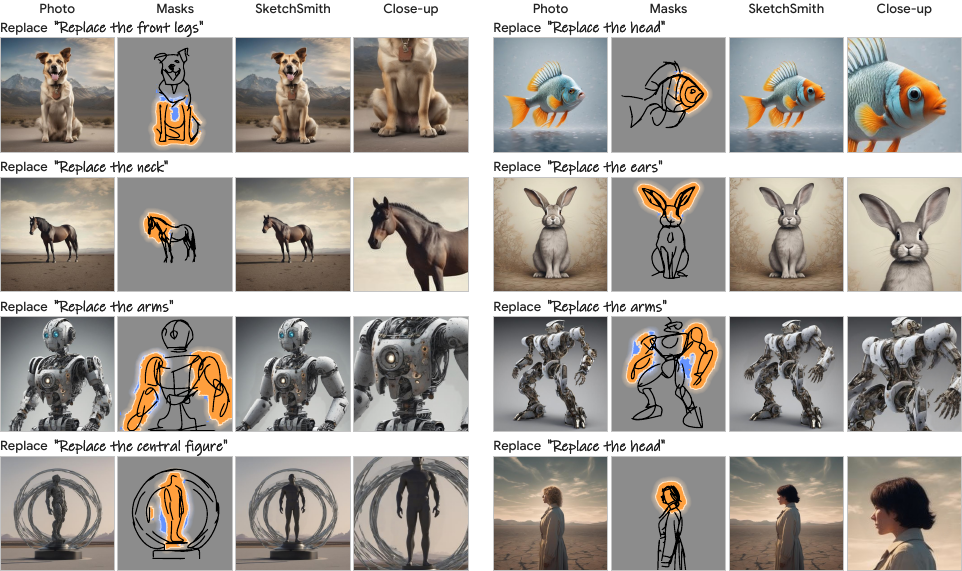}
    \caption{\textbf{More reasoning photo editing, continued.} Eight more images, shown as in \cref{fig:more_photo_a}.}
    \label{fig:more_photo_b}
\end{figure*}

\noindent\textbf{[vii] More Samples:} \cref{fig:more_edit_a,fig:more_edit_b} show \method on 24 more test pairs, completing and removing parts as in \cref{tab:downstream} and replacing them as in \cref{fig:editing}, and \cref{fig:more_photo_a,fig:more_photo_b} show 16 more photo replacements. None of these pairs appears in \cref{fig:editing} or \cref{fig:photo}.

